\documentclass[11pt]{article}

\usepackage[preprint]{acl}

\usepackage{times}
\usepackage{latexsym}
\usepackage[T1]{fontenc}
\usepackage[utf8]{inputenc}
\usepackage{microtype}
\usepackage{inconsolata}
\usepackage{graphicx}
\usepackage{booktabs}
\usepackage{amsmath}
\usepackage{placeins}   
\usepackage{capt-of}    

\graphicspath{{figures/}}

\newcommand{\abGold}{311}

\newcommand{\anAksharaGemmathree}{7}
\newcommand{\anAksharaLlama}{93}
\newcommand{\anAksharaQwen}{81}
\newcommand{\anAksharaTekken}{31}

\newcommand{\anNAkshara}{58,988}
\newcommand{\anNConjunct}{7,241}
\newcommand{\anNWords}{19,491}

\newcommand{\anPartialLlama}{85}
\newcommand{\anPartialQwen}{68}

\newcommand{\baCells}{12}
\newcommand{\baFallCells}{12}
\newcommand{\baFalseAbstMax}{6}
\newcommand{\baNAns}{689}
\newcommand{\baNUnans}{311}
\newcommand{\bytesWordBn}{17.9}
\newcommand{\bytesWordEn}{6.0}
\newcommand{\capLlamaHi}{11.4}
\newcommand{\capLlamaLo}{10.6}
\newcommand{\capMiniHi}{3.2}
\newcommand{\capMiniLo}{0.2}
\newcommand{\capQwenHi}{4.0}
\newcommand{\capQwenLo}{3.4}
\newcommand{\crInt}{$-$1.15}
\newcommand{\crIntLlama}{$-$6.70}
\newcommand{\crIntMini}{0.88}
\newcommand{\crIntP}{$p=0.001$}
\newcommand{\crIntPLlama}{$p<0.0001$}
\newcommand{\crIntPMini}{$p=0.29$}
\newcommand{\crIntPQwen}{$p=0.83$}
\newcommand{\crIntQwen}{$-$0.18}
\newcommand{\crIntSE}{0.36}
\newcommand{\crN}{60,000}
\newcommand{\dropOneTenLlamaBn}{$-$11.5}
\newcommand{\dropOneTenLlamaEn}{$-$1.5}

\newcommand{\dropOneTwentyFiveLlamaBn}{$-$16.6}

\newcommand{\dropOneTwentyFiveMiniBn}{$-$6.2}

\newcommand{\dropOneTwentyFiveQwenBn}{$-$6.6}

\newcommand{\dsDisagree}{13}
\newcommand{\dsEligible}{1,183}
\newcommand{\dsMulti}{153}

\newcommand{\dsNotIn}{30}
\newcommand{\dsQtypes}{factoid 843, causal 113, list 26, confirmation 18}
\newcommand{\dsTotal}{1,493}
\newcommand{\dsYesNo}{114}
\newcommand{\eoInt}{$-$0.58}

\newcommand{\eoIntP}{$p<0.0001$}

\newcommand{\eoIntSE}{0.09}

\newcommand{\eoN}{90,000}
\newcommand{\eoORBn}{0.27}
\newcommand{\eoOREn}{0.41}

\newcommand{\eoRatioQwenEn}{4.67}
\newcommand{\eoSlopeBn}{$-$1.88}
\newcommand{\eoSlopeEn}{$-$1.30}
\newcommand{\eoSlopeEnSE}{0.04}
\newcommand{\esLlamaBn}{$-$6.7}

\newcommand{\esMiniBn}{$-$5.8}

\newcommand{\esQwenBn}{$-$3.2}

\newcommand{\etN}{60,000}

\newcommand{\etThreeWay}{0.76}
\newcommand{\etThreeWayMini}{0.62}
\newcommand{\etThreeWayMiniP}{$p=0.03$}
\newcommand{\etThreeWayP}{$p<0.001$}
\newcommand{\etThreeWaySE}{0.20}

\newcommand{\ezEMQwen}{0.474}
\newcommand{\ezEMQwenSmall}{0.320}
\newcommand{\ezEMTitu}{0.013}

\newcommand{\ezFVTitu}{0.883}
\newcommand{\famTextsBn}{11,479}
\newcommand{\famTextsEn}{33,985}
\newcommand{\famTypesLlamaBn}{452}
\newcommand{\famTypesMiniBn}{1,240}
\newcommand{\famTypesQwenBn}{459}

\newcommand{\fcAnsFamOneTenMiniBn}{51}

\newcommand{\fcAnsRareOneTenMiniBn}{44}

\newcommand{\fcQwenBnRare}{10.956}
\newcommand{\fcQwenBnRnd}{10.955}

\newcommand{\fertEnHi}{1.27}
\newcommand{\fertEnLlama}{1.24}
\newcommand{\fertEnLo}{1.23}

\newcommand{\fertLlama}{8.14}
\newcommand{\fertQwen}{7.12}
\newcommand{\fertTekken}{2.77}
\newcommand{\fertTitu}{1.62}
\newcommand{\hfourHi}{0.87}
\newcommand{\hfourLo}{$-$0.40}
\newcommand{\hfourN}{8}
\newcommand{\hfourNtok}{6}
\newcommand{\hfourP}{$p=0.30$}
\newcommand{\hfourPnoT}{$p=0.80$}
\newcommand{\hfourPnoTF}{$p=0.63$}
\newcommand{\hfourR}{0.42}

\newcommand{\hfourRnoT}{$-$0.12}
\newcommand{\hfourRnoTF}{$-$0.23}
\newcommand{\hfourSpear}{0.30}
\newcommand{\hfourSpearP}{$p=0.47$}

\newcommand{\maxratioLlama}{1.24}
\newcommand{\maxratioQwen}{1.28}
\newcommand{\maxratioTekken}{2.42}

\newcommand{\mcSigEn}{44}
\newcommand{\mcTotBn}{36}
\newcommand{\mcTotEn}{48}

\newcommand{\obDiffOneTenMiniBn}{3.4}

\newcommand{\obDiffOneTwentyMiniBn}{4.1}

\newcommand{\obDiffPOneTenMiniBn}{$p=0.03$}

\newcommand{\obDiffPOneTwentyMiniBn}{$p=0.02$}

\newcommand{\obDiffUnsOneTenMiniBn}{1.9}

\newcommand{\obDiffUnsOneTwentyMiniBn}{3.2}

\newcommand{\obDriftN}{800}
\newcommand{\obDriftSame}{799}

\newcommand{\obFamFamOneTwentyMiniBn}{8.42}

\newcommand{\obFamFamOneTwentyQwenEn}{6.32}

\newcommand{\obFamRareOneTwentyMiniBn}{7.89}

\newcommand{\obFamRareOneTwentyQwenEn}{5.09}

\newcommand{\obGlAnsHi}{$-$1.3}
\newcommand{\obGlAnsLo}{$-$2.4}

\newcommand{\obGlBnCovOneTen}{0.38}
\newcommand{\obGlBnCovOneTwenty}{0.43}
\newcommand{\obGlBnOneTen}{0.45}
\newcommand{\obGlBnOneTwenty}{0.47}
\newcommand{\obGlEnCovOneTen}{0.04}
\newcommand{\obGlEnCovOneTwenty}{0.10}
\newcommand{\obGlEnOneTen}{$-$0.01}
\newcommand{\obGlEnOneTwenty}{$-$0.05}
\newcommand{\obGlPBnCovOneTen}{$p=0.06$}
\newcommand{\obGlPBnCovOneTwenty}{$p=0.16$}
\newcommand{\obGlPBnOneTen}{$p=0.006$}
\newcommand{\obGlPBnOneTwenty}{$p=0.002$}
\newcommand{\obGlPEnCovOneTen}{$p=0.82$}
\newcommand{\obGlPEnCovOneTwenty}{$p=0.65$}
\newcommand{\obGlPEnOneTen}{$p=0.90$}
\newcommand{\obGlPEnOneTwenty}{$p=0.49$}

\newcommand{\obSecFam}{$-$0.06}
\newcommand{\obSecFamP}{$p=0.009$}
\newcommand{\obSecN}{28,000}
\newcommand{\obSecRatio}{$-$3.08}
\newcommand{\obSecRatioP}{$p<0.0001$}

\newcommand{\obShareHiOneTwentyLlamaEn}{1.19}
\newcommand{\obShareHiOneTwentyMiniBn}{3.96}
\newcommand{\obShareHiOneTwentyMiniEn}{2.06}
\newcommand{\obShareHiOneTwentyQwenEn}{1.60}

\newcommand{\obShareLoOneTwentyLlamaEn}{0.27}
\newcommand{\obShareLoOneTwentyMiniBn}{1.27}
\newcommand{\obShareLoOneTwentyMiniEn}{0.61}
\newcommand{\obShareLoOneTwentyQwenEn}{0.54}

\newcommand{\obShareOneTwentyLlamaEn}{0.63}
\newcommand{\obShareOneTwentyMiniBn}{1.98}
\newcommand{\obShareOneTwentyMiniEn}{1.08}
\newcommand{\obShareOneTwentyQwenEn}{0.96}

\newcommand{\obUnseenFamOneTwentyQwenEn}{2.2}

\newcommand{\obUnseenRareOneTwentyQwenEn}{8.4}

\newcommand{\pOneEM}{0.18}
\newcommand{\pOneFV}{0.89}

\newcommand{\raEmpty}{0}
\newcommand{\raHours}{56}
\newcommand{\raInvEmptyEn}{163}
\newcommand{\raRows}{210,400}
\newcommand{\raTok}{273}
\newcommand{\retFiveTwelveBnHi}{0.31}
\newcommand{\retFiveTwelveBnLo}{0.19}

\newcommand{\retTwoKBnHi}{0.45}
\newcommand{\retTwoKBnLo}{0.32}

\newcommand{\testsPassed}{143}

\title{Same Text, More Tokens: A Controlled Test of the Token Tax on Bangla}

\author{Md. Mahir Jawad \\
  BRAC University \\
  Dhaka, Bangladesh \\
  {\small\texttt{md.mahir.jawad@g.bracu.ac.bd}}
  \And
  Faisal Ahmed \\
  BRAC University \\
  Dhaka, Bangladesh \\
  {\small\texttt{faisal.ahmed@g.bracu.ac.bd}}
  \And
  Badhan Das \\
  BRAC University \\
  Dhaka, Bangladesh \\
  {\small\texttt{badhan.das@bracu.ac.bd}}
}

\begin{document}
\maketitle

\begin{abstract}
Tokenizers split Bangla into far more tokens per word than English, and languages with more tokens per word tend to get lower LLM scores. This evidence compares different models and languages, so it cannot show that the extra tokens cause the lower scores. We test the link by intervention: the same model reads the same text cut into more tokens, with the decoded string identical byte for byte. We measure reading-comprehension accuracy on 1,000 native Bangla and 1,000 matched English questions with three open 7--8B models. Accuracy falls steadily as the token count rises, in every model and both languages. A familiarity control holds the token count fixed and varies how common the new pieces are; rare pieces are no worse than familiar ones, so unusual pieces do not explain the loss. Bangla is more sensitive than English in the planned model, but at matched splitting ratios the extra loss is clear for only one model. Tighter context budgets do not amplify the loss, and across eight models natural tokens per word do not predict Bangla accuracy. Fragmentation at test time has a real, causal cost, but it is not the main reason models differ.
\end{abstract}

\section{Introduction}

LLMs read tokens, not words. Subword vocabularies are fitted to text in which Bangla is rare, so a Bangla word is usually cut into many small pieces. On FLORES-200 \citep{nllb2022}, the Llama~3 tokenizer needs \fertLlama{} tokens per Bangla word but \fertEnLlama{} per English word, and \anPartialLlama\% of its Bangla tokens are only fragments of characters (Table~\ref{tab:fertility}). Bangla users therefore pay more per request, wait longer, and fit less text into the context window \citep{petrov2023unfairness,ahia2023cost}. Whether the extra tokens also make answers \emph{worse} is less clear.

Two recent studies link fertility (tokens per word) to accuracy. \citet{lundin2026tokentax} find that higher fertility goes with lower accuracy across 10 LLMs on 16 African languages. \citet{bhowmik2025script} find that Bengali needs about five times more tokens per word than English, but only a weak correlation with scores ($r=-0.23$) across 10 models. Both compare \emph{different} languages or models, which also differ in training data, script and size, so neither can show that token count causes the gap.

\begin{figure*}[t]
\centering
\includegraphics[width=\textwidth]{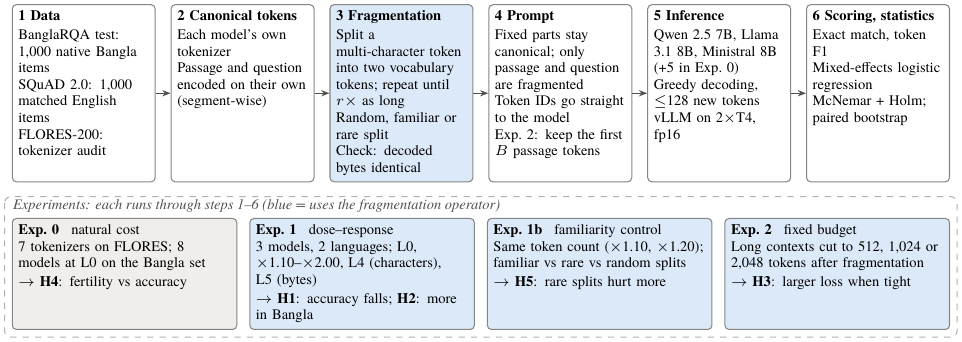}
\caption{Study overview. Every experiment passes items through the same six steps; only step~3 (the fragmentation operator) and, in Exp.~2, the budget cut in step~4 change between conditions. The decoded text is byte-identical across all conditions of an item.}
\label{fig:pipeline}
\end{figure*}

We ask: \emph{when the model and the content are held fixed, do more tokens per Bangla word cause lower accuracy?} We cut the same text into more tokens without changing a single byte of the decoded string, and measure the change in accuracy within each model. Our contributions are:
\begin{enumerate}\setlength\itemsep{0pt}
\item A within-model, interventional test of the token tax on native Bangla text, with a matched English control, three models and a full dose--response curve (Exp.~1).
\item A familiarity control (Exp.~1b) that holds the token count fixed and varies only how familiar the new pieces are. It addresses the main threat to such designs: that non-canonical tokens hurt because they are unusual, not because there are more of them \citep{zheng2025broken}.
\item A fixed-budget test of whether fragmentation hurts more when context is scarce (Exp.~2), a cross-model replication of the weak fertility--accuracy link on eight models, and an audit of how seven tokenizers cut Bangla characters and orthographic syllables (Exp.~0).
\end{enumerate}
Figure~\ref{fig:pipeline} gives an overview. We fixed four hypotheses in a dated plan before the main experiments and a fifth before the familiarity control: \textbf{H1} accuracy falls as tokens per word rise for the same text; \textbf{H2} Bangla is more sensitive than English; \textbf{H3} the loss is larger under tighter budgets; \textbf{H4} natural fertility correlates only weakly with accuracy across models; \textbf{H5} at the same token count, rare splits hurt more than familiar ones.

\section{Related work}

\paragraph{Tokenization cost.} \citet{petrov2023unfairness} define the tokenization \emph{premium}, the token count of a sentence relative to its translation in a reference language, and show large gaps between languages. \citet{ahia2023cost} show the same for commercial APIs priced per token. \citet{rust2021tokenizer} show that tokenizer quality affects monolingual performance of multilingual models. \citet{ali2024tokenizer} train LLMs with different tokenizers and find that fertility does not always predict downstream performance, and \citet{schmidt2024compression} argue that a good tokenizer is more than a good compressor.

\paragraph{Fertility and accuracy.} \citet{lundin2026tokentax} report regression slopes of 8 to 18 accuracy points per extra token per word on AfriMMLU. \citet{bhowmik2025script} study the English--Bengali gap and find that answer-format failures distort scores. Both studies are correlational.

\paragraph{Non-canonical tokenization.} A byte-level BPE vocabulary \citep{sennrich2016bpe} can encode one string as many token sequences, but a model sees almost only the canonical one in training. Sampling other segmentations during training makes translation models more robust \citep{kudo2018subword,provilkov2020bpedropout}. LLMs trained without such sampling still cope, though not fully \citep{chai2024tokenization}: \citet{zheng2025broken} report that Qwen~2.5 7B keeps 93.4\% of its performance under random tokenization and 90.8\% under character-level tokenization, and that two other models keep less. This robustness makes within-model manipulation possible, but it also raises the question our Exp.~1b answers: is a loss due to more tokens or to unusual tokens?

\paragraph{Bangla.} TituLLMs \citep{nahin2025titullms} extend the vocabulary for Bangla; MUTANT \citep{rana2026mutant} studies multilingual tokenizer design; RomanSetu \citep{husain2024romansetu} uses romanized input instead. BanglaRQA \citep{ekram2022banglarqa} is a natively written Bangla reading-comprehension dataset.

\section{Method}

\subsection{Data and units}
\textbf{Bangla.} 1,000 items from the BanglaRQA test split \citep{ekram2022banglarqa}: single-span and unanswerable questions whose gold answer appears verbatim in the passage, stratified by question type and answerability (\baNAns{} answerable, \baNUnans{} unanswerable; median passage 223 words).
\textbf{English.} 1,000 SQuAD~2.0 items \citep{rajpurkar2018squad2}, matched to the Bangla set on passage-length deciles and answerability within each decile. They are not translations: they match the task, length and answer mix.
\textbf{Tokenizer audit.} The 1,012 parallel sentences of FLORES-200 devtest.

\textbf{Units.} Bangla is written in an abugida. Its orthographic syllable (\emph{akshara}) is a consonant or a conjunct (\emph{juktakkhor}: consonants joined by the hasant, U+09CD), optionally followed by a dependent vowel sign (\emph{kar}). Unicode stores each consonant, hasant and vowel sign as its own code point, and each takes three bytes in UTF-8. In this paper a \emph{character} is one Unicode code point, so a split at a character boundary can still fall inside an akshara, for example between a consonant and its vowel sign. A \emph{word} is a whitespace-separated string in both languages. Bangla words carry case endings, classifiers and verb inflections, and take \bytesWordBn{} bytes on average in FLORES-200, against \bytesWordEn{} for English.

\subsection{The fragmentation operator}
We start from the canonical token IDs of the passage and the question. We repeatedly pick a token that spans a character boundary and replace it with two vocabulary tokens, split at that boundary, until the sequence is $r$ times as long as the canonical one. A seeded generator picks the token and the split point (\emph{random} splits). The decoded text must equal the original byte for byte; the code fails otherwise, and tests check this for every tokenizer and for Bangla conjuncts, the hasant, vowel signs, digits and mixed scripts.

\begin{figure*}[t]
\centering
\includegraphics[width=0.86\textwidth]{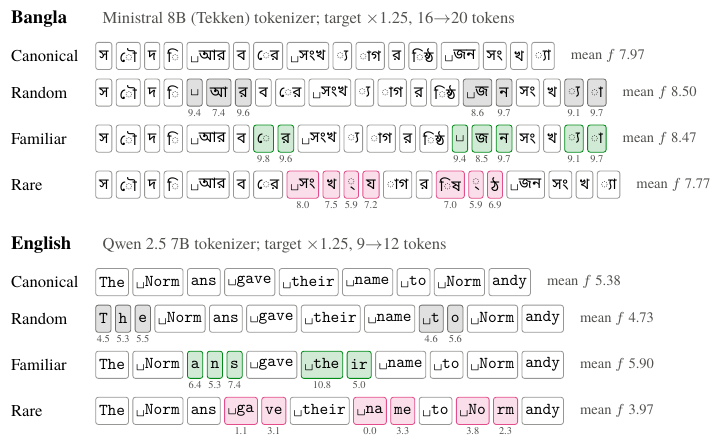}
\caption{The fragmentation operator on real tokenizer output (target $\times$1.25; seed 0). Each box is one token (\textvisiblespace{} marks a leading space; a dotted circle marks a vowel sign or hasant shown on its own). Filled boxes are new pieces, with their familiarity $f(t)=\log(1+\text{count})$ below. All four rows decode to the same bytes and, within a language, have the same number of tokens. Familiar splits make common pieces (English \emph{the}+\emph{ir}); rare splits make unusual ones (\emph{na}+\emph{me}, $f=0$) and, in Bangla, break conjuncts at the hasant.}
\label{fig:operator}
\end{figure*}

Figure~\ref{fig:operator} shows the operator on two real examples. Levels: L0 (canonical); $\times$1.10, $\times$1.20, $\times$1.25 (three seeds each); $\times$1.50 and $\times$2.00 where reachable; L4 (every token cut at all character boundaries that leave vocabulary tokens); and L5 (one token per UTF-8 byte, supplementary). Bangla cannot be stretched far at character boundaries on Qwen and Llama (maximum $\times$\maxratioQwen{} and $\times$\maxratioLlama), because most of their Bangla tokens are already no larger than one character (Section~\ref{sec:exp0}); Ministral's Tekken tokenizer allows $\times$\maxratioTekken. We always analyse the \emph{measured} ratio.

\subsection{Familiarity-guided splits (Exp.~1b)}\label{sec:fam}
To separate ``more tokens'' from ``unusual tokens'', we keep the operator and the target count, and change only \emph{which} split is made. The familiarity of token $t$ is $f(t)=\log(1+c(t))$, where $c(t)$ is its count when held-out text in the same language is tokenized canonically: BanglaRQA training passages and questions (passages that overlap the evaluation set removed; \famTextsBn{} texts) and SQuAD~2.0 training paragraphs and questions from articles not in the evaluation set (\famTextsEn{} texts). At each step, the \emph{familiar} arm makes the split whose two new pieces have the highest $\min(f_\text{left}, f_\text{right})$; the \emph{rare} arm makes the split with the lowest $\max(f_\text{left}, f_\text{right})$; ties are broken by a seeded generator. Both arms reach the same token count as the random splits of Exp.~1 ($\times$1.10 and $\times$1.20).

\subsection{Prompting and inference}
\begin{figure}[t]
\centering
\includegraphics[width=\columnwidth]{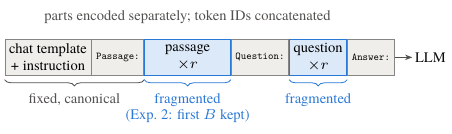}
\caption{Segment-wise prompt assembly. Gray parts are always canonical; only the passage and question (blue) are fragmented. In Exp.~2 the passage is cut to its first $B$ tokens \emph{after} fragmentation (Appendix~\ref{app:operator}, Figure~\ref{fig:budget}).}
\label{fig:prompt}
\end{figure}

Each prompt is assembled from separately encoded parts (Figure~\ref{fig:prompt}): chat template and instruction, passage, question header, question, answer header. Only the passage and question are fragmented, and token IDs are passed straight to the model, so conditions differ only in how the content is cut. The prompt is zero-shot in the passage's language and asks for a short span copied from the passage, or a fixed reply if there is no answer (\emph{unanswerable}; in Bangla \emph{uttor nei}, `no answer'; Appendix~\ref{app:prompt}). Decoding is greedy with at most 128 new tokens.

\textbf{Models.} Exp.~1, 1b and 2 use the instruction-tuned Qwen~2.5 7B \citep{qwen2024qwen25}, Llama~3.1 8B \citep{grattafiori2024llama3} and Ministral 8B \citep{mistral2024ministraux}, all with byte-level BPE tokenizers; Ministral uses the Tekken tokenizer \citep{mistral2024nemo}. Exp.~0 adds Qwen~2.5 3B, Llama~3.2 3B, Gemma~2 2B \citep{gemma2024gemma2}, Gemma~3 4B \citep{gemma2025gemma3} and TituLLM 3B \citep{nahin2025titullms}. Inference ran on 2$\times$ T4 GPUs in fp16 with vLLM \citep{kwon2023vllm} (Gemma: transformers, float32). Revisions and settings are in Appendix~\ref{app:models}; data preparation, pilots, the full run log with quality checks, and all secondary results are in Appendices~\ref{app:data}--\ref{app:repro}.

\subsection{Experiments}
\textbf{Exp.~0}: token cost and token anatomy of seven tokenizers on FLORES-200, and L0 accuracy of eight models on the Bangla set. \textbf{Exp.~1}: three models, both languages, all levels, no context limit. \textbf{Exp.~1b}: familiar and rare arms at $\times$1.10 and $\times$1.20; it was designed after Exp.~1--2, and its hypothesis, conditions and analysis were fixed before it ran. Random and L0 rows are reused from Exp.~1 after a drift check: \obDriftSame{} of \obDriftN{} L0 outputs re-generated in the Exp.~1b session are identical to Exp.~1 (the one difference scores the same). \textbf{Exp.~2}: long contexts (gold passage plus distractor passages from other articles, $\geq$4,000 canonical tokens under every main tokenizer, gold position balanced over start, middle and end), cut to 512, 1,024 or 2,048 tokens \emph{after} fragmentation, keeping the start. Items keep their gold label when the cut removes the answer. A planned ``no limit'' condition at every level was too costly for our compute, so H3 compares tighter budgets with the loosest one.

\subsection{Scoring and statistics}
We report Exact Match (EM) and token F1 after normalisation (NFC; punctuation including the Bangla dari removed; Bangla digits mapped to ASCII; SQuAD rules for English). ``Unanswerable'' is its own label.

\textbf{H1/H2:} mixed-effects logistic regression \citep{bates2015lme4}, $\text{correct} \sim \log(\text{ratio}) \times \text{lang} + (1|\text{item}) + (1|\text{model})$, English as reference, plus per-model fits; L5 excluded. Paired tests against L0: exact McNemar tests \citep{mcnemar1947} with Holm correction \citep{holm1979}, and paired bootstrap (10,000 resamples).
\textbf{H5:} at each ratio, $\text{correct} \sim \text{arm} \times \text{lang} + (1|\text{item}) + (1|\text{model})$ over the random, familiar and rare arms, with and without two item-level covariates that describe \emph{where} the arms split: the share of passage words split and whether the gold answer span is split. The rare$-$familiar contrast tests H5 (negative = H5).
\textbf{H3:} $\log(\text{ratio}) \times \text{lang} \times \text{budget}$ with the loosest budget as reference.
\textbf{H4:} Pearson correlation across models between natural Bangla tokens per word and Bangla EM.

\section{Results}

\begin{table*}[t]
\centering\small
\setlength{\tabcolsep}{5pt}
\begin{tabular}{lrrrrrrrr}
\toprule
Tokenizer & Vocab & \multicolumn{2}{c}{Tokens / word} & Premium & \multicolumn{3}{c}{Bangla tokens} & Max split \\
\cmidrule(lr){3-4}\cmidrule(lr){6-8}
 & & Bangla & English & & bytes/token & sub-char.\ (\%) & aksharas cut (\%) & (Bangla) \\
\midrule
GPT-2 & 50,257 & 13.32 & 1.23 & 9.72 & 1.34 & 92 & 100 & 1.00 \\
Llama 3 (3.1/3.2) & 128,256 & 8.14 & 1.24 & 5.91 & 2.20 & 85 & 93 & 1.24 \\
Qwen 2.5 & 151,665 & 7.12 & 1.26 & 5.10 & 2.51 & 68 & 81 & 1.28 \\
Gemma 2 & 256,000 & 3.70 & 1.23 & 2.71 & 4.83 & 0 & 39 & -- \\
Mistral Tekken & 131,072 & 2.77 & 1.27 & 1.97 & 6.45 & 3 & 31 & 2.42 \\
Gemma 3 & 262,145 & 1.68 & 1.24 & 1.22 & 10.62 & 0 & 7 & -- \\
TituLLM & 170,497 & 1.62 & 1.24 & 1.18 & 11.02 & 25 & 11 & 4.25 \\
\bottomrule
\end{tabular}
\caption{Natural token cost on FLORES-200 devtest (1,012 parallel sentences). Premium: Bangla tokens over English tokens for the same sentence (mean). Sub-char.: share of Bangla tokens that start or end inside a UTF-8 character. Aksharas cut: share of Bangla orthographic syllables with a token boundary inside. Max split: the largest length ratio our operator reaches on Bangla at character boundaries (--: not byte-level BPE, not used in Exp.~1--2). Llama~3.1 and~3.2 share one tokenizer.}
\label{tab:fertility}
\end{table*}

\subsection{Exp.~0: natural cost and accuracy across models (H4)}\label{sec:exp0}
English needs \fertEnLo--\fertEnHi{} tokens per word under every tokenizer; Bangla needs \fertQwen--\fertLlama{} under the Qwen and Llama tokenizers and \fertTitu--\fertTekken{} under Tekken, Gemma~3 and TituLLM (Table~\ref{tab:fertility}). The Qwen and Llama pieces are mostly smaller than a character: \anPartialQwen\% and \anPartialLlama\% of their Bangla tokens start or end inside a UTF-8 character, and a token boundary cuts \anAksharaQwen\% and \anAksharaLlama\% of aksharas, including every conjunct. Tekken cuts \anAksharaTekken\% of aksharas and Gemma~3 \anAksharaGemmathree\% (Appendix~\ref{app:exp0}). This is why the operator has so little room on Qwen and Llama.

Across the eight models, natural Bangla tokens per word do not predict Bangla EM: $r=$ \hfourR{} [\hfourLo, \hfourHi], \hfourP{} (Appendix~\ref{app:exp0}). The positive sign comes from TituLLM, which has the lowest fertility but writes full sentences instead of spans (EM \ezEMTitu); without it, $r=$ \hfourRnoT{} (\hfourPnoT; not pre-specified). Model size and training matter more: Qwen~2.5 7B is best (EM \ezEMQwen) despite high fertility, while Qwen~2.5 3B, with the same tokenizer, scores \ezEMQwenSmall. \textbf{H4 is consistent with the data}, in line with \citet{bhowmik2025script}; with eight models the test has little power.

\begin{table*}[t]
\centering\footnotesize
\setlength{\tabcolsep}{4.5pt}
\begin{tabular}{llrrrrrrrrl}
\toprule
Model & Language & L0 & $\times$1.10 & $\times$1.20 & $\times$1.25 & $\times$1.50 & $\times$2.00 & L4 & L5$^\dagger$ & Tok/word L0$\to$L4 \\
\midrule
Qwen 2.5 7B & Bangla & 0.475 & 0.441 & 0.419 & 0.409 & -- & -- & 0.404 & 0.016 & 7.38$\to$9.44 ($\times$1.28) \\
Qwen 2.5 7B & English & 0.732 & 0.707 & 0.693 & 0.686 & 0.658 & 0.631 & 0.571 & 0.556 & 1.34$\to$6.23 ($\times$4.67) \\
\addlinespace
Llama 3.1 8B & Bangla & 0.381 & 0.266 & 0.224 & 0.215 & -- & -- & 0.213 & 0.085 & 8.39$\to$10.46 ($\times$1.25) \\
Llama 3.1 8B & English & 0.637 & 0.622 & 0.603 & 0.591 & 0.564 & 0.501 & 0.311 & 0.310 & 1.31$\to$6.23 ($\times$4.80) \\
\addlinespace
Ministral 8B & Bangla & 0.434 & 0.403 & 0.382 & 0.372 & 0.309 & 0.249 & 0.196 & 0.000 & 2.88$\to$6.91 ($\times$2.40) \\
Ministral 8B & English & 0.650 & 0.617 & 0.601 & 0.590 & 0.560 & 0.518 & 0.426 & 0.428 & 1.34$\to$6.23 ($\times$4.67) \\
\bottomrule
\end{tabular}
\caption{Exp.~1: exact match by fragmentation level (1,000 items per language; random levels averaged over three seeds). --: not reachable for Bangla at character boundaries. Last column: measured tokens per word at L0 and L4, and the measured ratio at L4 (means over items). $^\dagger$Supplementary (splits inside characters); in English almost every character is one byte, so L5 is close to L4.}
\label{tab:exp1}
\end{table*}

\begin{figure*}[t]
\centering
\includegraphics[width=0.9\textwidth]{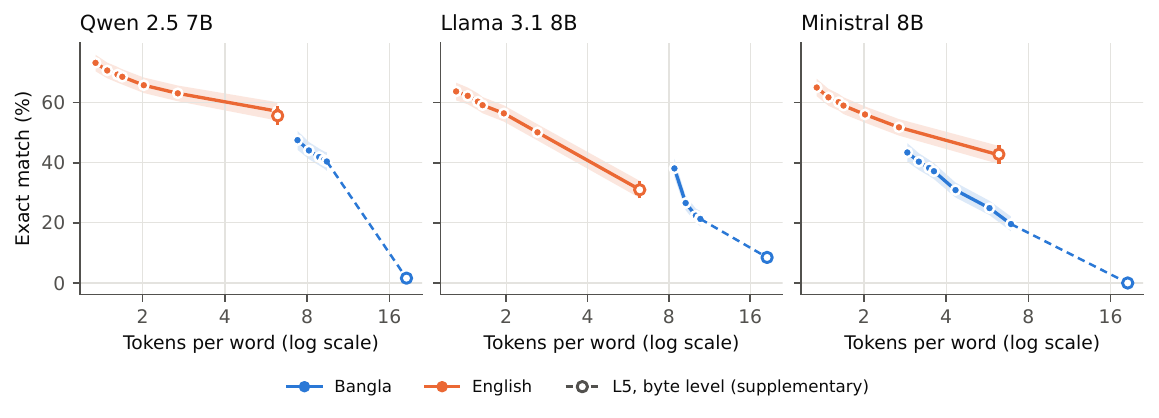}
\caption{Exp.~1: exact match against measured tokens per word, with 95\% item-bootstrap CIs (bands). Each line is the same text cut into more tokens, from L0 (left end) to L4; hollow points are L5.}
\label{fig:exp1}
\end{figure*}

\subsection{Exp.~1: controlled fragmentation (H1, H2)}
Accuracy falls as the same text is cut into more tokens, in every model and both languages (Table~\ref{tab:exp1}, Figure~\ref{fig:exp1}). At $\times$1.25, Bangla EM changes by \dropOneTwentyFiveQwenBn{} points (Qwen), \dropOneTwentyFiveLlamaBn{} (Llama) and \dropOneTwentyFiveMiniBn{} (Ministral). All \mcTotBn{} Bangla level-by-seed comparisons with L0 are significant after Holm correction, and \mcSigEn{} of \mcTotEn{} English ones. The steepest drop is Llama on Bangla, where 10\% more tokens already cost \dropOneTenLlamaBn{} points (English: \dropOneTenLlamaEn).

The loss falls on answerable and on unanswerable items alike, in all \baCells{} model--language--answerability cells at L4 (Appendix~\ref{app:exp1}): models copy the right span less often and also recognise unanswerable questions less often. They do not retreat into the fixed reply, which they give for at most \baFalseAbstMax\% of answerable items at any level (descriptive; not pre-specified).

\begin{table*}[t]
\centering\small
\begin{tabular}{lrrll}
\toprule
 & English slope (SE) & Bangla slope & Interaction (Bangla) & Interaction, matched range \\
\midrule
Qwen 2.5 7B & $-$1.37 (0.08) & $-$3.63 & $-$2.26 (0.48), $p<0.0001$ & $-$0.18 (0.83), $p=0.83$ \\
Llama 3.1 8B & $-$2.42 (0.08) & $-$9.95 & $-$7.53 (0.58), $p<0.0001$ & $-$6.70 (0.87), $p<0.0001$ \\
Ministral 8B & $-$1.84 (0.08) & $-$3.17 & $-$1.33 (0.14), $p<0.0001$ & 0.88 (0.84), $p=0.29$ \\
\addlinespace
Joint (3 models) & $-$1.30 (0.04) & $-$1.88 & $-$0.58 (0.09), $p<0.0001$ & $-$1.15 (0.36), $p=0.001$ \\
\bottomrule
\end{tabular}
\caption{Exp.~1 mixed models (log-odds per unit $\log$ ratio; SE in brackets; L0--L4). The Bangla slope is the English slope plus the interaction. Planned model: all levels. Matched range (not pre-specified): only the ratios both languages reach (L0, $\times$1.10, $\times$1.20, $\times$1.25). All fits converged; none singular.}
\label{tab:glmer1}
\end{table*}

\textbf{H1 is supported.} In the planned model ($n=$ \eoN{} answers), the slope is \eoSlopeEn{} (SE \eoSlopeEnSE) for English and \eoSlopeBn{} for Bangla (Table~\ref{tab:glmer1}): doubling the token count for the same text multiplies the odds of a correct answer by about \eoOREn{} in English and \eoORBn{} in Bangla. In plain units, each extra token per word costs about 3--7 EM points within a model (Bangla: Qwen \esQwenBn, Llama \esLlamaBn, Ministral \esMiniBn), less than the 8--18 points that \citet{lundin2026tokentax} estimate across languages.

\textbf{H2 is supported in the planned model, with a limit.} The interaction is \eoInt{} (SE \eoIntSE, \eoIntP). But English is pushed to far higher ratios than Bangla on Qwen and Llama, and the English curve flattens at high ratios, so the planned model partly compares slopes over different ranges. Restricted to the ratios both languages reach, the joint interaction remains negative, but per model only Llama shows a clear Bangla penalty; Qwen and Ministral show none (Table~\ref{tab:glmer1}).

\subsection{Exp.~1b: more tokens or unusual tokens? (H5)}

\begin{table*}[t]
\centering\small
\begin{tabular}{llr rrrr rrrr}
\toprule
 & & & \multicolumn{4}{c}{$\times$1.10} & \multicolumn{4}{c}{$\times$1.20} \\
\cmidrule(lr){4-7}\cmidrule(lr){8-11}
Model & Language & L0 & Random & Familiar & Rare & R$-$F & Random & Familiar & Rare & R$-$F \\
\midrule
Qwen 2.5 7B & English & 0.732 & 0.703 & 0.725 & 0.718 & $-$0.7 & 0.685 & 0.689 & 0.687 & $-$0.2 \\
Llama 3.1 8B & English & 0.637 & 0.624 & 0.620 & 0.623 & 0.3 & 0.598 & 0.606 & 0.588 & $-$1.8 \\
Ministral 8B & English & 0.650 & 0.617 & 0.626 & 0.627 & 0.1 & 0.604 & 0.610 & 0.613 & 0.3 \\
Ministral 8B & Bangla & 0.434 & 0.403 & 0.392 & 0.426 & 3.4$^{*}$ & 0.387 & 0.351 & 0.392 & 4.1$^{*}$ \\
\bottomrule
\end{tabular}
\caption{Exp.~1b: exact match at the same token count with random, familiar and rare splits (1,000 items each). R$-$F: rare minus familiar, in EM points; $^{*}$exact McNemar $p<0.05$ after Holm correction. H5 predicts negative R$-$F. Bangla arms run only on Ministral (see text).}
\label{tab:exp1b}
\end{table*}

\textbf{The manipulation.} In English the arms differ clearly at the same token count: at $\times$1.20 on Qwen, the mean familiarity of the content tokens is \obFamFamOneTwentyQwenEn{} for familiar and \obFamRareOneTwentyQwenEn{} for rare splits, and the share of pieces never seen in the reference text is \obUnseenFamOneTwentyQwenEn\% versus \obUnseenRareOneTwentyQwenEn\% (Appendix~\ref{app:exp1b}). The other two models are similar. In Bangla on Ministral the gap is smaller (\obFamFamOneTwentyMiniBn{} vs \obFamRareOneTwentyMiniBn). On Qwen and Llama, Bangla cannot be manipulated at all: their tokenizers cut Bangla into a few hundred character-sized or smaller pieces (\famTypesQwenBn{} and \famTypesLlamaBn{} distinct types in the Bangla reference text, against \famTypesMiniBn{} for Ministral), every piece has been seen, and the rare arm is indistinguishable from random (mean familiarity \fcQwenBnRare{} vs \fcQwenBnRnd{} at $\times$1.10 on Qwen). A CPU check before the GPU run found this, and we ran the Bangla arms on Ministral only.

\begin{figure*}[t]
\centering
\includegraphics[width=\textwidth]{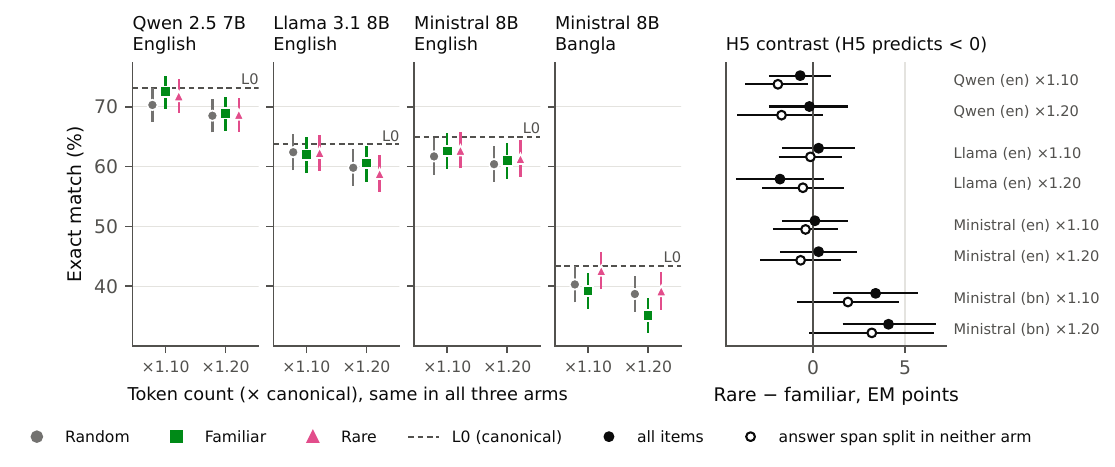}
\caption{Exp.~1b. Left: exact match at the same token count with random, familiar and rare splits (dashed: L0; bars: 95\% item-bootstrap CIs). Right: the H5 contrast, rare minus familiar, for all items (filled) and for items whose gold answer is split in neither arm (hollow), with 95\% paired-bootstrap CIs. H5 predicts values below zero; none is significantly below zero after Holm correction. The Bangla gap in favour of rare splits shrinks once answer-span splits are removed.}
\label{fig:exp1b}
\end{figure*}

\textbf{Results.} \textbf{H5 is not supported} (Table~\ref{tab:exp1b}, Figure~\ref{fig:exp1b}). In English, rare and familiar splits give the same accuracy on all three models (differences within $\pm$2 points, none significant); the joint rare$-$familiar contrast is \obGlEnOneTen{} (\obGlPEnOneTen) at $\times$1.10 and \obGlEnOneTwenty{} (\obGlPEnOneTwenty) at $\times$1.20 (Table~\ref{tab:glmer1b}). In Bangla on Ministral, rare splits score \emph{higher} than familiar ones, by \obDiffOneTenMiniBn{} and \obDiffOneTwentyMiniBn{} EM points (Holm \obDiffPOneTenMiniBn{} and \obDiffPOneTwentyMiniBn), the opposite of H5. This gap is mostly explained by where the arms split: the familiar arm splits the gold answer span more often (\fcAnsFamOneTenMiniBn\% vs \fcAnsRareOneTenMiniBn\% of answerable items at $\times$1.10), and an answer split is the strongest predictor in every fit that includes it (log-odds \obGlAnsLo{} to \obGlAnsHi). With the two covariates, the Bangla contrast shrinks and is no longer significant (\obGlBnCovOneTen, \obGlPBnCovOneTen; \obGlBnCovOneTwenty, \obGlPBnCovOneTwenty), and on items whose answer is split in neither arm it is \obDiffUnsOneTenMiniBn{} and \obDiffUnsOneTwentyMiniBn{} points (n.s.).

\begin{table}[t]
\centering\footnotesize
\setlength{\tabcolsep}{2.5pt}
\begin{tabular}{lll}
\toprule
 & English (3 models) & Bangla (Ministral) \\
\midrule
$\times$1.10 & \obGlEnOneTen{} (\obGlPEnOneTen) & \obGlBnOneTen{} (\obGlPBnOneTen) \\
\quad + covariates & \obGlEnCovOneTen{} (\obGlPEnCovOneTen) & \obGlBnCovOneTen{} (\obGlPBnCovOneTen) \\
$\times$1.20 & \obGlEnOneTwenty{} (\obGlPEnOneTwenty) & \obGlBnOneTwenty{} (\obGlPBnOneTwenty) \\
\quad + covariates & \obGlEnCovOneTwenty{} (\obGlPEnCovOneTwenty) & \obGlBnCovOneTwenty{} (\obGlPBnCovOneTwenty) \\
\bottomrule
\end{tabular}
\caption{H5 contrast (rare minus familiar, log-odds) from mixed models with random intercepts for item (and model, English). Covariates: share of passage words split; gold answer span split. Negative values would support H5. All fits converged; none singular.}
\label{tab:glmer1b}
\end{table}

\textbf{Share of the loss.} If unusual pieces drove the Exp.~1 loss, familiar splits should lose much less than rare ones. At $\times$1.20, the loss with familiar splits divided by the loss with rare splits is \obShareOneTwentyQwenEn{} [\obShareLoOneTwentyQwenEn, \obShareHiOneTwentyQwenEn] (Qwen), \obShareOneTwentyLlamaEn{} [\obShareLoOneTwentyLlamaEn, \obShareHiOneTwentyLlamaEn] (Llama) and \obShareOneTwentyMiniEn{} [\obShareLoOneTwentyMiniEn, \obShareHiOneTwentyMiniEn] (Ministral) in English, and \obShareOneTwentyMiniBn{} [\obShareLoOneTwentyMiniBn, \obShareHiOneTwentyMiniBn] in Bangla. All intervals include or exceed 1: familiar splits cost as much as rare ones. (At $\times$1.10 the losses are too small for a stable ratio.) In a secondary model over all arms, the log ratio stays a strong predictor with familiarity in the model (\obSecRatio, \obSecRatioP), while familiarity has a small effect in the unexpected direction (\obSecFam, \obSecFamP).

\subsection{Exp.~2: fixed token budget (H3)}
A budget hides many answers, because the cut keeps the start of the context and only a third of the gold passages sit there: at 512 tokens the gold answer is visible for only \retFiveTwelveBnLo--\retFiveTwelveBnHi{} of answerable Bangla items at L0, against \retTwoKBnLo--\retTwoKBnHi{} at 2,048. Fragmentation still lowers accuracy at every budget. \textbf{H3 is not supported}: no fit shows a steeper fragmentation loss at tighter budgets ($n=$ \etN; Appendix~\ref{app:exp2}). In the joint model the Bangla slope is \emph{flatter} at 512 than at 2,048 (three-way term \etThreeWay, SE \etThreeWaySE, \etThreeWayP); per model, the Bangla terms are not significant for Qwen and Llama, and positive for Ministral (\etThreeWayMini, \etThreeWayMiniP).

\section{Discussion}

\paragraph{Fragmentation has a causal cost.} With model and content fixed, cutting the same text into more tokens lowers accuracy, for three tokenizers, in both languages, with a clear dose--response. The within-model cost (about 3--7 points per extra token per word) is smaller than the correlational estimates, which also carry differences between languages, data and models.

\paragraph{What the intervention shows.} We change the segmentation at test time, for models trained on canonical segmentation only. The result is therefore the cost of reading the same text in more, non-canonical tokens. It does not tell us how a model \emph{trained} with a higher-fertility tokenizer would perform; that needs retraining. The dose--response, the English control and Exp.~1b narrow the readings of our result, but they do not close this gap.

\paragraph{The count, not the strangeness of the pieces.} The obvious alternative is that non-canonical tokens hurt because they are rare in training. Exp.~1b does not support this. In English, where the arms differ clearly in familiarity, rare and familiar splits cost the same. In Bangla on Ministral, rare splits did slightly better, and this difference is largely explained by how often the answer span is split. Familiar splits lose as much accuracy as rare ones, so the loss tracks the number of tokens. One reading is that what matters is how many pieces a word, and especially the answer span, is broken into, not which pieces are used. For Bangla on Qwen and Llama the question cannot even be asked: their canonical tokens are already at or below character size, so every extra split produces familiar pieces.

\paragraph{But fertility does not rank models.} Across eight models, natural tokens per word did not predict Bangla accuracy. Both results can be true: fragmentation hurts a given model, but models differ in size, data and instruction following, which matter more. TituLLM shows this: its tokenizer is the most efficient, but it does not follow the answer format, as \citet{bhowmik2025script} also report.

\paragraph{Is Bangla more fragile?} In the planned model, yes; at matched ratios, clearly only for Llama. The count alone does not explain this: the same 10\% increase costs Llama \dropOneTenLlamaBn{} points in Bangla and \dropOneTenLlamaEn{} in English. Llama is the model with the most tokens per Bangla word, and \anPartialLlama\% of its Bangla tokens are fragments of characters, so its extra splits fall between byte fragments, not between word pieces. A model that already reads Bangla in such small pieces may have less room to absorb further splitting. Our design cannot test this, and the familiarity control could not be run for Bangla on this model.

\paragraph{Budgets.} We expected fragmentation to hurt more under tight budgets, because a more fragmented passage shows less text. The answer is indeed cut out more often, but the slope was flatter at 512 tokens. A likely reason is that the budget, not the splitting, decides most items: at 512 tokens most Bangla answers are out of view at L0 already, so splitting has fewer items left to change. This reading is ours and was not tested.

\paragraph{Implications.} A more efficient Bangla tokenizer should help a given model, through cost and plausibly through accuracy, but it will not by itself close the gap between models. For Bangla, the first step is a vocabulary that keeps characters and aksharas whole.

\section{Conclusion}
Cutting the same Bangla text into more tokens causes lower LLM accuracy, in every model we tested. In our familiarity control, unusual pieces did not add to the loss: it tracks the number of tokens (in Bangla this could be tested on one model only). Bangla is more sensitive than English in the planned model but not consistently across models; tighter budgets did not amplify the loss; and natural fertility does not predict which model is best. Future work should test models trained with randomized tokenizations, tokenizers retrained to keep Bangla aksharas whole, long-context Bangla reading, romanized input, larger models, and meaning-based scoring for Bangla answers.

\section*{Limitations}
\begin{itemize}\setlength\itemsep{1pt}
\item \textbf{Test-time intervention.} We re-segment text for models trained on canonical tokens. This shows the cost of fragmentation for a given model, not the effect of training with a different tokenizer.
\item \textbf{Familiarity is a proxy.} We measure familiarity by token counts in held-out text from the same datasets, not in the models' (unknown) training data. It describes single pieces: the share of adjacent token pairs that also occur in canonical text differs little between the arms (Appendix~\ref{app:exp1b}), so Exp.~1b does not test how unusual a token \emph{sequence} is.
\item \textbf{Bangla familiarity rests on one model.} On Qwen and Llama the Bangla familiarity of split pieces cannot be varied, so the Bangla part of Exp.~1b uses Ministral only. In English, the share of words split is nearly collinear with the arm, which makes its covariate estimate imprecise.
\item \textbf{Limited range for Bangla.} At character boundaries Bangla can be stretched only to about $\times$\maxratioLlama--\maxratioQwen{} on Qwen and Llama; English reaches about $\times$\eoRatioQwenEn.
\item \textbf{Different source data.} The English control is matched, not translated, which affects the language main effect but not within-language slopes.
\item \textbf{Few, mid-size models; one task.} Three 7--8B models in Exp.~1--2, so the random effect for model rests on three levels and we also report per-model fits; eight models in Exp.~0, which gives the correlation little power. All results are for extractive reading comprehension.
\item \textbf{Reduced ``no limit'' condition.} It was run only at L0 on 200 items, so H3 compares budgets with each other.
\item \textbf{Exact match is strict} for Bangla morphology; we report F1 but no meaning-based judge.
\item \textbf{Length cap and numerics.} In Exp.~1, \capLlamaLo--\capLlamaHi\% of Llama's Bangla answers hit the 128-token cap at every level from L0 to L4. Batched fp16 inference can change outputs slightly; one minor library update occurred between sessions, and the drift check found no effect on scores.
\end{itemize}

\section*{Ethical considerations}
We use public datasets under their licences (Appendix~\ref{app:data}) and open-weight models under the terms of their model cards; no human subjects were involved. Our results concern the cost of tokenization for a large, under-served language community; we hope they inform fairer tokenizer design rather than rankings of models.

\bibliography{refs}

\appendix

\section{Prompt}\label{app:prompt}
\begin{figure}[!ht]
\centering
\includegraphics[width=\columnwidth]{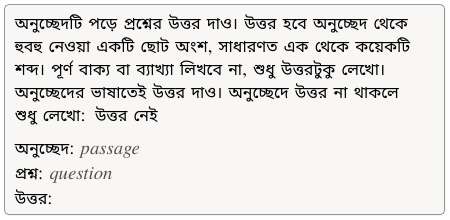}
\caption{The Bangla prompt: instruction, then the three headers (passage, question, answer). The last words of the instruction are the fixed reply for unanswerable questions.}
\label{fig:promptbn}
\end{figure}

English instruction:
\begin{quote}\small
Read the passage and answer the question. The answer is a short span copied exactly from the passage, usually one to a few words. Do not write a full sentence or an explanation; write only the answer. Answer in the same language as the passage. If the passage does not contain the answer, write only: unanswerable
\end{quote}
It is followed by \texttt{Passage:}, \texttt{Question:} and \texttt{Answer:} inside each model's official chat template. The Bangla prompt (Figure~\ref{fig:promptbn}) has the same meaning and was checked by a native speaker; its fixed reply is \emph{uttor nei} (`no answer'). A BOS token is added only if the tokenizer adds one by default and the template lacks it. A prediction counts as ``unanswerable'' if it equals the fixed reply of either language (models sometimes switch language). An answer is \emph{format-valid} if it is one non-empty line of at most 25 words. The wording was chosen in a pilot on Qwen~2.5 7B (Appendix~\ref{app:pilots}) and fixed before the main runs.

\section{Models and settings}\label{app:models}
Table~\ref{tab:models} lists the models. Decoding is greedy with at most 128 new tokens, in fp16, with vLLM 0.34.0/0.35.0 and tensor parallelism over two T4 GPUs (free cloud notebooks). Gemma ran in float32 with transformers 5.20.2, because vLLM refuses Gemma in fp16 and the T4 has no bf16. Batches are sorted by prompt length; the batch size is logged per answer. Mixed models: R 4.4.2 with lme4 2.1.0. Seeds: 42 for sampling, 0--2 for random fragmentation (Exp.~1), 0 elsewhere. Per-segment fragmentation seeds are derived from (item, segment, run seed) by SHA-256, so results do not depend on run order.

\begin{table}[!ht]
\centering\scriptsize
\setlength{\tabcolsep}{2pt}
\begin{tabular}{ll}
\toprule
Model & Hugging Face ID @ revision \\
\midrule
Qwen 2.5 7B & \texttt{Qwen2.5-7B-Instruct} @ \texttt{a09a354} \\
Llama 3.1 8B & \texttt{Llama-3.1-8B-Instruct} @ \texttt{0e9e39f} \\
Ministral 8B & \texttt{Ministral-8B-Instruct-2410} @ \texttt{2f494a1} \\
Qwen 2.5 3B & \texttt{Qwen2.5-3B-Instruct} @ \texttt{aa8e725} \\
Llama 3.2 3B & \texttt{Llama-3.2-3B-Instruct} @ \texttt{0cb88a4} \\
Gemma 2 2B & \texttt{gemma-2-2b-it} @ \texttt{299a856} \\
Gemma 3 4B & \texttt{gemma-3-4b-it} @ \texttt{093f9f3} \\
TituLLM 3B & \texttt{titulm-llama-3.2-3b-v2.0-Instruct-v1.0}\\ & \quad @ \texttt{6a96004} \\
\bottomrule
\end{tabular}
\caption{Models and pinned revisions. The first three are used in Exp.~1, 1b and~2; all eight in Exp.~0.}
\label{tab:models}
\end{table}

\section{Data preparation}\label{app:data}
\textbf{Bangla.} The BanglaRQA test split has \dsTotal{} questions. We dropped \dsMulti{} multiple-span and \dsYesNo{} yes/no questions (SQuAD~2.0 has neither, and exact match is ill-defined for multiple spans), \dsDisagree{} questions whose two annotators disagree on the answer type, and \dsNotIn{} single-span questions whose gold answer does not appear verbatim in the NFC-normalised passage. Of the \dsEligible{} eligible questions we sampled 1,000, stratified by question type and answerability (seed 42). The test split reuses one question ID for two different questions; we renamed the second. Table~\ref{tab:data} describes the two sets.

\textbf{English.} SQuAD~2.0 train and validation were pooled, because validation alone has too few long paragraphs. Items were matched to the Bangla set on passage-length deciles (whitespace words) and on answerability within each decile, with at most six questions per paragraph; no decile fell short. Neighbouring paragraphs were never joined, since that could make an unanswerable question answerable.

\textbf{Order.} Both files are stored in a fixed pseudo-random order (SHA-256 of the item ID), so any prefix used by a pilot or by the reduced ``no limit'' condition of Exp.~2 is a fair sample.

\textbf{FLORES-200.} Devtest from the original release; CSV escaping left in some Bangla lines was undone and all text NFC-normalised. Words are whitespace tokens in both languages.

\textbf{Exp.~2 contexts.} Gold passage plus distractor passages from other articles (Bangla: BanglaRQA validation and test passages; English: SQuAD~2.0 validation paragraphs), added until the context has at least 4,000 canonical tokens under each main tokenizer, so one fixed text serves all models. Distractors with the same title or containing a gold answer are skipped; the gold passage is placed at the start, middle or end in equal shares.

\textbf{Familiarity corpora} (Exp.~1b) are described in Section~\ref{sec:fam}.

\textbf{Licences.} BanglaRQA is released under CC BY-NC-SA 4.0, and SQuAD~2.0 and FLORES-200 under CC BY-SA 4.0 (dataset cards). We use them for research only and redistribute item IDs and model outputs, not the datasets.

\begin{table}[!ht]
\centering\footnotesize
\setlength{\tabcolsep}{3pt}
\begin{tabular}{lrr}
\toprule
 & Bangla & English \\
\midrule
Items & 1,000 & 1,000 \\
Distinct passages & 299 & 791 \\
Answerable & 689 & 689 \\
Unanswerable & 311 & 311 \\
Passage words & 223 [100, 369] & 224 [101, 369] \\
Answer words & 2 [1, 12] & 2 [1, 7] \\
\bottomrule
\end{tabular}
\caption{Evaluation sets after preparation. Passage and answer words: median [10th, 90th percentile]; words are whitespace tokens; answer words over answerable items. Bangla question types: \dsQtypes.}
\label{tab:data}
\end{table}

\section{Fragmentation operator: details and checks}\label{app:operator}
\textbf{Algorithm.} (1) Map the canonical IDs of a segment to their bytes and find all code-point starts in the segment. (2) A \emph{candidate split} of a token is a code-point start strictly inside it such that both halves are vocabulary tokens. (3) \emph{Random} mode picks a splittable token and a split point with a seeded generator; \emph{guided} mode (Exp.~1b) keeps all candidate splits in a priority queue ordered by $\min(f_\text{left}, f_\text{right})$ (familiar) or $\max(f_\text{left}, f_\text{right})$ (rare) and re-scores the two new pieces after each split. Both repeat until the segment has $\lceil r\cdot n_0\rceil$ tokens or no split is left (we record whether the target was reached). (4) L4 splits every token into the largest number of vocabulary pieces that begin and end at character boundaries (dynamic programming per token); L5 uses one byte token per UTF-8 byte. (5) The new sequence must decode to the same bytes and the same string as the canonical one, and must not be shorter; otherwise the code raises an error. Tokenizers that are not byte-level BPE (Gemma~2 and~3) are used only at L0.

\begin{figure}[!ht]
\centering
\includegraphics[width=\columnwidth]{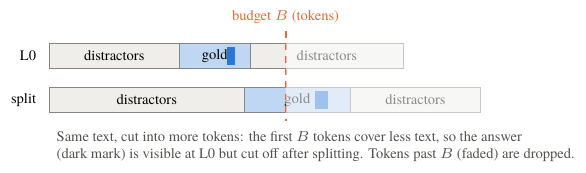}
\caption{Schematic of the Exp.~2 budget cut (bar lengths are illustrative, not data).}
\label{fig:budget}
\end{figure}

\textbf{Budget cut (Exp.~2).} After fragmentation, the passage keeps its first $B$ tokens; if the cut falls inside a character, tokens are dropped until the kept bytes end on a character boundary. The question is always kept whole (Figure~\ref{fig:budget}).

\textbf{Ceilings.} Table~\ref{tab:ceilings} gives the reachable range on the evaluation items. Under Qwen and Llama, Bangla already has more than one token per character at L0 (most tokens are parts of a character; Table~\ref{tab:anatomy}), so splitting at character boundaries adds little. This is why our Bangla range is short there, and why the familiarity of new pieces cannot be varied (Appendix~\ref{app:exp1b}). Byte-level splitting (L5) gives the same number of tokens per Bangla word under every tokenizer.

\textbf{Tests.} \testsPassed{} automated tests pass. They cover byte-identical round trips for five tokenizers (with Bangla conjuncts, the hasant, vowel signs, Bangla digits and mixed scripts), the guided mode (edge cases, determinism, reaching the target), budget truncation, segment-wise prompt building with the chat templates (including BOS handling), scoring and normalisation, the run configuration, and the analysis code on synthetic data with a planted effect. The GPU notebook runs a subset of these tests first and stops if any fails.

\begin{table}[!ht]
\centering\footnotesize
\setlength{\tabcolsep}{3pt}
\begin{tabular}{llrrrrr}
\toprule
 & & \multicolumn{3}{c}{Tokens / word} & \multicolumn{2}{c}{Max ratio} \\
\cmidrule(lr){3-5}\cmidrule(lr){6-7}
Tokenizer & Lang. & L0 & L4 & L5 & L4 & L5 \\
\midrule
Qwen 2.5 & Bangla & 7.38 & 9.45 & 18.48 & 1.28 & 2.50 \\
 & English & 1.34 & 6.21 & 6.22 & 4.62 & 4.63 \\
Llama 3 & Bangla & 8.39 & 10.46 & 18.48 & 1.25 & 2.20 \\
 & English & 1.30 & 6.21 & 6.22 & 4.76 & 4.77 \\
Mistral Tekken & Bangla & 2.88 & 6.91 & 18.48 & 2.40 & 6.41 \\
 & English & 1.34 & 6.21 & 6.22 & 4.62 & 4.63 \\
GPT-2 & Bangla & 13.86 & 13.87 & 18.48 & 1.00 & 1.33 \\
 & English & 1.29 & 6.21 & 6.22 & 4.82 & 4.82 \\
\bottomrule
\end{tabular}
\caption{Fragmentation ceilings on the 1,000 evaluation items per language. Max ratio: the largest length ratio reachable at character boundaries (L4) and at bytes (L5). GPT-2 \citep{radford2019gpt2} is shown as an extreme case; no experiment uses it.}
\label{tab:ceilings}
\end{table}

\section{Pilot studies}\label{app:pilots}
\textbf{Pilot 1} ran Qwen~2.5 7B on 100 Bangla items at every Exp.~1 level with a first prompt (v1) and at most 64 new tokens. Bangla EM at L0 was only \pOneEM{} (format-valid \pOneFV): the model often answered in a full sentence, and 64 tokens cut some Bangla answers. The comparison across levels was still fair, but EM was near the floor.

\textbf{Pilot 2} compared three prompts on 100 items per language at L0 and L4 (Table~\ref{tab:pilot2}): v1; v2, which asks for the span only; and v2 with two worked examples from the training splits. We adopted v2 without examples: it gives the best Bangla F1 and full format validity, while the examples hurt Bangla unanswerable detection and nearly double the Bangla prompt. We also raised the limit to 128 new tokens, because Bangla answers to ``why'' questions still hit 64. These choices were made on pilot items only and fixed before the main runs; pilot outputs are not used in any test of H1--H5.

\begin{table*}[!t]
\centering\footnotesize
\setlength{\tabcolsep}{3.5pt}
\begin{tabular}{llrrlrrrr}
\toprule
Prompt & Lang. & F1 L0 & F1 L4 & Change [95\% CI] & F1 unans. & Valid & Cap (\%) & Prompt tok. \\
\midrule
v1 & Bangla & 0.391 & 0.349 & $-$4.2 [$-$11.4, 2.9] & 0.469 & 0.89 & 61 & 1,812 \\
v1 & English & 0.782 & 0.621 & $-$16.1 [$-$25.7, $-$6.8] & 0.848 & 0.96 & 1 & 376 \\
v2 (adopted) & Bangla & 0.634 & 0.572 & $-$6.2 [$-$12.5, $-$0.2] & 0.469 & 1.00 & 17 & 1,904 \\
v2 (adopted) & English & 0.801 & 0.693 & $-$10.9 [$-$18.9, $-$2.9] & 0.818 & 1.00 & 0 & 400 \\
v2 + examples & Bangla & 0.588 & 0.530 & $-$5.8 [$-$11.7, $-$0.2] & 0.375 & 1.00 & 10 & 3,363 \\
v2 + examples & English & 0.837 & 0.696 & $-$14.1 [$-$21.1, $-$8.0] & 0.818 & 1.00 & 0 & 740 \\
\bottomrule
\end{tabular}
\caption{Pilot 2 (Qwen~2.5 7B, 100 items per language, at most 64 new tokens). Change: F1 change from L0 to L4 in points (paired item bootstrap). The last four columns are at L0: F1 on unanswerable items, share format-valid, share hitting the 64-token cap, mean prompt tokens.}
\label{tab:pilot2}
\end{table*}

\section{Runs and quality checks}\label{app:runs}
Table~\ref{tab:runs} lists every GPU run. In total the valid runs produced \raRows{} answers from \raTok{}M prompt tokens in about \raHours{} GPU-hours of generation (model loading and downloads excluded). Every run was checked before analysis: each expected (item, level, seed, budget) key appears exactly once; every prompt length equals a local re-build of the same prompt; no output is empty (\raEmpty{} in all valid runs); and the share of answers that hit the new-token cap is reported by level. L0 answers repeated across experiments agree (Exp.~1 vs Exp.~0; Exp.~1b drift check, Table~\ref{tab:drift}).

Events that changed a run:
(i) The first Exp.~0 run of Ministral is \textbf{invalid} and is not analysed: the inference library installed a package that made the tokenizer load through a different backend, so the fixed prompt parts were no longer canonical (\raInvEmptyEn{} English answers were empty). We fixed the loader, added a test, re-ran the model, and made the notebook stop whenever a pre-run test fails.
(ii) vLLM refused Gemma in fp16; Gemma~3 4B and Gemma~2 2B ran in float32 with transformers. Gemma~2 9B, named in the plan, does not fit two T4s in float32 and was replaced by Gemma~2 2B, which has the same tokenizer.
(iii) One Exp.~2 session stopped before generating because of a context-length setting; it was fixed (with a test) and re-run.
(iv) Ministral's Exp.~2 run was split into two sessions because of the GPU quota; the second resumed from the first, whose rows were kept unchanged.
(v) In Exp.~1, the share of Bangla answers that hit the 128-token cap is \capLlamaLo--\capLlamaHi\% for Llama, \capQwenLo--\capQwenHi\% for Qwen and \capMiniLo--\capMiniHi\% for Ministral across L0--L4; for Qwen and Llama it does not change with the level, so it does not bias the comparison.

\begin{table*}[!t]
\centering\scriptsize
\setlength{\tabcolsep}{4pt}
\begin{tabular}{llrrrrrr}
\toprule
Run & Model & Answers & Unique keys & Empty & Hit cap & Prompt tok.\ (M) & GPU-hours \\
\midrule
Pilot 1 (prompt v1, 64 new tokens) & Qwen 2.5 7B & 1,200 & 1,200 & 0 & -- & 2.7 & 0.62 \\
\addlinespace[2pt]
Pilot 2: prompt v1 & Qwen 2.5 7B & 400 & 400 & 0 & 138 & 0.6 & 0.11 \\
\addlinespace[2pt]
Pilot 2: prompt v2 (adopted) & Qwen 2.5 7B & 400 & 400 & 0 & 34 & 0.6 & 0.11 \\
\addlinespace[2pt]
Pilot 2: v2 + 2 examples & Qwen 2.5 7B & 400 & 400 & 0 & 22 & 1.0 & 0.16 \\
\addlinespace[2pt]
Exp.~0 Ministral, run 1 (invalid) & Ministral 8B & 2,000 & 1,999 & 0 & 13 & 1.2 & 0.10 \\
\addlinespace[2pt]
Exp.~0 & Gemma 2 2B & 2,000 & 2,000 & 0 & 1 & 1.5 & 0.72 \\
 & Gemma 3 4B & 2,000 & 2,000 & 0 & 0 & 0.9 & 0.64 \\
 & Llama 3.1 8B & 2,000 & 2,000 & 0 & 107 & 2.8 & 0.32 \\
 & Llama 3.2 3B & 2,000 & 2,000 & 0 & 102 & 2.8 & 0.18 \\
 & Ministral 8B & 2,000 & 2,000 & 0 & 2 & 1.2 & 0.11 \\
 & Qwen 2.5 3B & 2,000 & 2,000 & 0 & 68 & 2.5 & 0.11 \\
 & Qwen 2.5 7B & 2,000 & 2,000 & 0 & 37 & 2.5 & 0.21 \\
 & TituLLM 3B & 2,000 & 2,000 & 0 & 256 & 0.9 & 0.06 \\
\addlinespace[2pt]
Exp.~1 & Llama 3.1 8B & 30,000 & 30,000 & 0 & 1,519 & 46.2 & 10.31 \\
 & Ministral 8B & 36,000 & 36,000 & 0 & 172 & 34.6 & 6.28 \\
 & Qwen 2.5 7B & 30,000 & 30,000 & 0 & 477 & 42.6 & 7.87 \\
\addlinespace[2pt]
Exp.~1b & Llama 3.1 8B & 4,200 & 4,200 & 0 & 0 & 2.0 & 0.26 \\
 & Ministral 8B & 8,400 & 8,400 & 0 & 15 & 5.6 & 0.80 \\
 & Qwen 2.5 7B & 4,200 & 4,200 & 0 & 0 & 2.0 & 0.22 \\
\addlinespace[2pt]
Exp.~2 & Llama 3.1 8B & 24,400 & 24,400 & 0 & 1,258 & 39.6 & 10.21 \\
 & Ministral 8B & 30,400 & 30,400 & 0 & 283 & 41.9 & 8.99 \\
 & Qwen 2.5 7B & 24,400 & 24,400 & 0 & 145 & 38.4 & 7.50 \\
\bottomrule
\end{tabular}
\caption{All GPU runs, both languages combined (from the raw outputs). GPU-hours: generation time on 2$\times$T4, summed per batch. Pilot 1 did not yet log cap hits. The invalid Ministral run is kept as a record only.}
\label{tab:runs}
\end{table*}

\begin{table}[!ht]
\centering\footnotesize
\begin{tabular}{lrr}
\toprule
Model (language) & L0 items & Identical to Exp.~1 \\
\midrule
Qwen (en) & 200 & 200 \\
Llama (en) & 200 & 200 \\
Ministral (en) & 200 & 199 \\
Ministral (bn) & 200 & 200 \\
\bottomrule
\end{tabular}
\caption{Exp.~1b drift check: L0 re-generated in the Exp.~1b session (first 200 items) against Exp.~1. The one differing answer (``Huns'' vs ``The Huns'') scores the same.}
\label{tab:drift}
\end{table}

\section{Exp.~0: additional results}\label{app:exp0}
\textbf{Token anatomy.} Table~\ref{tab:anatomy} describes the canonical Bangla tokens of each tokenizer on FLORES-200 devtest (\anNWords{} words, \anNAkshara{} aksharas, \anNConjunct{} of them with a conjunct). We segment aksharas with a regular expression: a consonant (with optional nukta), any number of hasant-plus-consonant pairs, an optional vowel sign or final hasant, and optional candrabindu, anusvara or visarga; or an independent vowel with the same optional signs. An akshara is \emph{cut} if a token boundary falls strictly inside it. The older byte-level vocabularies (GPT-2, Llama~3, Qwen~2.5) have few merges for Bangla: most of their tokens are parts of a three-byte character, and almost no word is a single token. Tekken, Gemma~3 and TituLLM keep most aksharas whole. TituLLM adds Bangla tokens to the Llama~3 vocabulary \citep{nahin2025titullms}: it has the longest tokens, but a quarter of its tokens are still parts of a character. This analysis is descriptive and was not pre-specified.

\begin{table*}[!t]
\centering\footnotesize
\setlength{\tabcolsep}{5pt}
\begin{tabular}{lrrrrrrr}
\toprule
 & \multicolumn{3}{c}{Bangla tokens (\%)} & Characters & \multicolumn{2}{c}{Cut by a token boundary (\%)} & Words that are \\
\cmidrule(lr){2-4}\cmidrule(lr){6-7}
Tokenizer & part of a char. & one char. & two or more & per token & aksharas & conjuncts & one token (\%) \\
\midrule
GPT-2 & 92.3 & 7.5 & 0.2 & 0.50 & 100.0 & 100.0 & 0.9 \\
Llama 3 (3.1/3.2) & 84.6 & 15.0 & 0.3 & 0.82 & 92.7 & 100.0 & 0.7 \\
Qwen 2.5 & 67.7 & 32.1 & 0.2 & 0.94 & 81.2 & 100.0 & 0.4 \\
Gemma 2 & 0.0 & 41.1 & 58.9 & 1.80 & 38.6 & 81.1 & 11.2 \\
Mistral Tekken & 3.0 & 26.2 & 70.9 & 2.41 & 31.0 & 60.9 & 26.0 \\
Gemma 3 & 0.0 & 15.3 & 84.7 & 3.96 & 6.7 & 20.8 & 59.2 \\
TituLLM & 25.3 & 11.5 & 63.1 & 4.11 & 10.6 & 21.8 & 65.2 \\
\bottomrule
\end{tabular}
\caption{Anatomy of canonical Bangla tokens on FLORES-200 devtest. A character is one Unicode code point (three UTF-8 bytes in Bangla). Part of a char.: the token starts or ends inside a character. Conjuncts: aksharas that contain consonant + hasant + consonant.}
\label{tab:anatomy}
\end{table*}

\begin{figure}[!ht]
\centering
\includegraphics[width=\columnwidth]{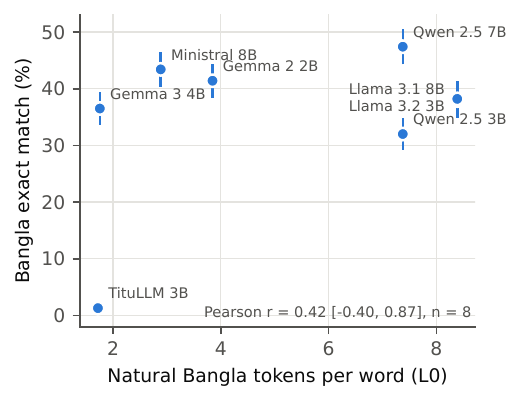}
\caption{Exp.~0: Bangla EM against natural Bangla tokens per word across eight models (95\% item-bootstrap CIs). Models that share a tokenizer share an $x$ value.}
\label{fig:exp0}
\end{figure}

\textbf{Accuracy across models.} Table~\ref{tab:exp0} and Figure~\ref{fig:exp0} give the L0 results. The H4 correlation is Pearson $r=$ \hfourR{} [\hfourLo, \hfourHi], \hfourP{} over \hfourN{} models (\hfourNtok{} distinct tokenizers); Spearman $\rho=$ \hfourSpear{} (\hfourSpearP). Without TituLLM (not pre-specified): \hfourRnoT{} (\hfourPnoT) for EM and \hfourRnoTF{} (\hfourPnoTF) for F1. TituLLM is format-valid on only \ezFVTitu{} of Bangla answers.

\begin{table}[!ht]
\centering\scriptsize
\setlength{\tabcolsep}{2pt}
\begin{tabular}{lrcrrr}
\toprule
Model & Tok/w & EM [95\% CI] & F1 & Valid & En EM \\
\midrule
Qwen 2.5 7B & 7.38 & 0.474 [0.443, 0.505] & 0.668 & 1.000 & 0.731 \\
Ministral 8B & 2.88 & 0.434 [0.403, 0.465] & 0.627 & 0.992 & 0.650 \\
Gemma 2 2B & 3.85 & 0.414 [0.384, 0.444] & 0.586 & 0.998 & 0.589 \\
Llama 3.1 8B & 8.39 & 0.382 [0.352, 0.413] & 0.603 & 1.000 & 0.636 \\
Llama 3.2 3B & 8.39 & 0.379 [0.349, 0.409] & 0.557 & 0.999 & 0.518 \\
Gemma 3 4B & 1.75 & 0.365 [0.336, 0.394] & 0.595 & 0.998 & 0.494 \\
Qwen 2.5 3B & 7.38 & 0.320 [0.292, 0.348] & 0.485 & 0.996 & 0.632 \\
TituLLM 3B & 1.72 & 0.013 [0.007, 0.020] & 0.181 & 0.883 & 0.004 \\
\bottomrule
\end{tabular}
\caption{Exp.~0: eight models on the 1,000 Bangla items at L0. Tok/w: Bangla tokens per word on the evaluation items. Valid: share of format-valid answers.}
\label{tab:exp0}
\end{table}

\section{Exp.~1: additional results}\label{app:exp1}
\begin{figure*}[!t]
\centering
\includegraphics[width=0.8\textwidth]{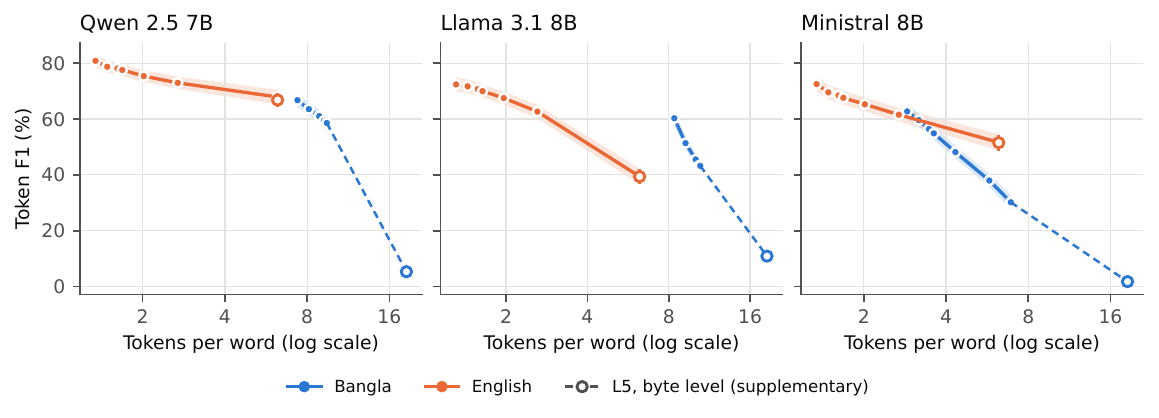}
\caption{Exp.~1: token F1 against measured tokens per word (95\% item-bootstrap CIs; hollow points: L5).}
\label{fig:exp1f1}
\end{figure*}

\textbf{Effect size and matched range.} Table~\ref{tab:effect} gives the loss per extra token per word. The matched-range model (not pre-specified; Table~\ref{tab:glmer1}) gives a joint interaction of \crInt{} (SE \crIntSE, \crIntP) over $n=$ \crN{} answers; per model, Qwen \crIntQwen{} (\crIntPQwen), Llama \crIntLlama{} (\crIntPLlama), Ministral \crIntMini{} (\crIntPMini). Token F1 shows the same pattern as EM (Figure~\ref{fig:exp1f1}). The paired tests use exact McNemar tests for each level and seed against L0, Holm-corrected within model and language.

\textbf{Answerable and unanswerable items.} Table~\ref{tab:answerability} splits EM by item type (\baNAns{} answerable and \baNUnans{} unanswerable items per language; not pre-specified). From L0 to L4, EM falls in all \baFallCells{} of \baCells{} model--language--type cells. On unanswerable items a correct answer is the fixed reply, so a fall there means that the model abstains less and answers with a span instead. On answerable items the fixed reply is rare at every level. Fragmentation therefore does not push models towards the fixed reply; it makes both span copying and abstention less reliable.

\begin{table}[!ht]
\centering\footnotesize
\setlength{\tabcolsep}{3pt}
\begin{tabular}{lcc}
\toprule
Model & Bangla & English \\
\midrule
Qwen 2.5 7B & $-$3.2 [$-$4.6, $-$1.9] & $-$3.0 [$-$3.6, $-$2.5] \\
Llama 3.1 8B & $-$6.7 [$-$8.0, $-$5.4] & $-$6.6 [$-$7.2, $-$6.0] \\
Ministral 8B & $-$5.8 [$-$6.6, $-$5.0] & $-$4.3 [$-$4.9, $-$3.6] \\
\bottomrule
\end{tabular}
\caption{Exp.~1 effect size: EM points lost per extra token per word (within-item linear slope over L0--L4, item-clustered 95\% CI).}
\label{tab:effect}
\end{table}

\begin{table*}[!t]
\centering\footnotesize
\setlength{\tabcolsep}{5pt}
\begin{tabular}{llrrrrrrrr}
\toprule
 & & \multicolumn{3}{c}{EM, answerable} & \multicolumn{3}{c}{EM, unanswerable} & \multicolumn{2}{c}{Fixed reply on answerable (\%)} \\
\cmidrule(lr){3-5}\cmidrule(lr){6-8}\cmidrule(lr){9-10}
Model & Language & L0 & $\times$1.20 & L4 & L0 & $\times$1.20 & L4 & L0 & L4 \\
\midrule
Qwen 2.5 7B & Bangla & 0.463 & 0.403 & 0.396 & 0.502 & 0.454 & 0.421 & 1.2 & 0.1 \\
Qwen 2.5 7B & English & 0.717 & 0.667 & 0.525 & 0.765 & 0.751 & 0.672 & 4.4 & 4.5 \\
\addlinespace
Llama 3.1 8B & Bangla & 0.392 & 0.207 & 0.203 & 0.357 & 0.262 & 0.235 & 0.0 & 0.0 \\
Llama 3.1 8B & English & 0.716 & 0.663 & 0.325 & 0.463 & 0.471 & 0.280 & 1.0 & 1.0 \\
\addlinespace
Ministral 8B & Bangla & 0.440 & 0.386 & 0.180 & 0.421 & 0.374 & 0.232 & 0.9 & 3.0 \\
Ministral 8B & English & 0.720 & 0.669 & 0.478 & 0.495 & 0.451 & 0.312 & 2.3 & 3.5 \\
\bottomrule
\end{tabular}
\caption{Exp.~1 by item type ($\times$1.20: mean of three seeds). Fixed reply on answerable: share of answerable items answered with the ``no answer'' reply.}
\label{tab:answerability}
\end{table*}

\section{Exp.~1b: additional results}\label{app:exp1b}
\textbf{Feasibility check.} Before any GPU run we built all familiar, rare and random variants for all 1,000 items, two languages and three models on CPU and measured the arms (Table~\ref{tab:famcheck}). In English the arms separate on all three models. In Bangla they separate on Ministral but not on Qwen or Llama: there, no piece is unseen and the rare arm is indistinguishable from random (mean familiarity \fcQwenBnRare{} vs \fcQwenBnRnd{} at $\times$1.10 on Qwen), so we ran the Bangla arms on Ministral only. The arms also differ in \emph{where} they split (share of words split, answer split), which is why these two covariates were added to the analysis before the run.

\begin{table}[!ht]
\centering\scriptsize
\setlength{\tabcolsep}{2pt}
\begin{tabular}{llrrlr}
\toprule
 & & \multicolumn{2}{c}{EM loss vs L0} & & \\
\cmidrule(lr){3-4}
Model & Ratio & Fam. & Rare & Share [95\% CI] & Undef. \\
\midrule
Qwen (en) & $\times$1.10 & 0.7 & 1.4 & 0.50 [$-$1.50, 2.83] & 120 \\
 & $\times$1.20 & 4.3 & 4.5 & 0.96 [0.54, 1.60] & 0 \\
Llama (en) & $\times$1.10 & 1.7 & 1.4 & 1.21 [$-$2.50, 6.75] & 107 \\
 & $\times$1.20 & 3.1 & 4.9 & 0.63 [0.27, 1.19] & 0 \\
Ministral (en) & $\times$1.10 & 2.4 & 2.3 & 1.04 [0.42, 3.00] & 15 \\
 & $\times$1.20 & 4.0 & 3.7 & 1.08 [0.61, 2.06] & 0 \\
Ministral (bn) & $\times$1.10 & 4.2 & 0.8 & 5.25 [$-$28.55, 33.00] & 301 \\
 & $\times$1.20 & 8.3 & 4.2 & 1.98 [1.27, 3.96] & 0 \\
\bottomrule
\end{tabular}
\caption{Share of loss: (L0$-$familiar)/(L0$-$rare), with a 10,000-sample item bootstrap. Undef.: bootstrap samples where the rare loss is $\le 0$ and the ratio is undefined (they are dropped); at $\times$1.10 the losses are too small for a stable ratio.}
\label{tab:share}
\end{table}

\begin{table}[!ht]
\centering\footnotesize
\setlength{\tabcolsep}{3pt}
\begin{tabular}{lll}
\toprule
Term & Estimate (SE) & $p$ \\
\midrule
log(ratio) & $-$3.08 (0.32) & $p<0.0001$ \\
Familiarity ($z$) & $-$0.06 (0.02) & $p=0.009$ \\
Bangla & $-$2.73 (0.20) & $p<0.0001$ \\
\bottomrule
\end{tabular}
\caption{Exp.~1b secondary model: $\text{correct}\sim\log(\text{ratio})+\text{familiarity}+\text{lang}+(1|\text{item})+(1|\text{model})$ over L0 and the random, familiar and rare arms of the four model--language pairs ($n=$ \obSecN{} answers). Familiarity: mean $f(t)$ of the content tokens, standardised within model and language.}
\label{tab:secondary1b}
\end{table}

\textbf{Token sequences.} Table~\ref{tab:famcheck} also gives the share of adjacent token pairs that occur in the canonically tokenized reference text (added after the run; descriptive). Any splitting lowers this share, and it differs little between the arms. The arms therefore vary how familiar single pieces are, not how familiar the token sequence is.

\begin{table*}[!t]
\centering\scriptsize
\setlength{\tabcolsep}{4.5pt}
\begin{tabular}{ll rrrrr rrrrr}
\toprule
 & & \multicolumn{5}{c}{$\times$1.10} & \multicolumn{5}{c}{$\times$1.20} \\
\cmidrule(lr){3-7}\cmidrule(lr){8-12}
Model & Arm & Fam. & Unseen\% & Pairs\% & Words\% & Ans.\% & Fam. & Unseen\% & Pairs\% & Words\% & Ans.\% \\
\midrule
Qwen (en) & L0 & 6.22 & 2.7 & 61 & -- & -- & 6.22 & 2.7 & 61 & -- & -- \\
 & random & 6.00 & 3.4 & 50 & 9 & 30 & 5.87 & 3.8 & 42 & 17 & 45 \\
 & familiar & 6.34 & 2.4 & 51 & 5 & 17 & 6.32 & 2.2 & 43 & 10 & 30 \\
 & rare & 5.49 & 7.7 & 48 & 13 & 30 & 5.09 & 8.4 & 39 & 24 & 49 \\
\addlinespace[2pt]
Qwen (bn) & L0 & 11.24 & 0.0 & 100 & -- & -- & 11.24 & 0.0 & 100 & -- & -- \\
 & random & 10.96 & 0.0 & 85 & 32 & 67 & 10.72 & 0.0 & 72 & 53 & 78 \\
 & familiar & 11.11 & 0.0 & 90 & 50 & 71 & 10.83 & 0.0 & 74 & 51 & 77 \\
 & rare & 10.96 & 0.0 & 85 & 32 & 68 & 10.72 & 0.0 & 72 & 52 & 78 \\
\addlinespace[2pt]
Llama (en) & L0 & 6.06 & 2.8 & 59 & -- & -- & 6.06 & 2.8 & 59 & -- & -- \\
 & random & 5.86 & 3.5 & 48 & 9 & 30 & 5.73 & 3.9 & 41 & 17 & 49 \\
 & familiar & 6.22 & 2.5 & 50 & 6 & 24 & 6.21 & 2.3 & 42 & 10 & 40 \\
 & rare & 5.33 & 8.2 & 46 & 13 & 29 & 4.93 & 9.0 & 38 & 23 & 46 \\
\addlinespace[2pt]
Llama (bn) & L0 & 11.73 & 0.0 & 100 & -- & -- & 11.73 & 0.0 & 100 & -- & -- \\
 & random & 11.57 & 0.0 & 94 & 35 & 69 & 11.45 & 0.0 & 89 & 57 & 79 \\
 & familiar & 11.71 & 0.0 & 96 & 50 & 72 & 11.53 & 0.0 & 88 & 53 & 78 \\
 & rare & 11.57 & 0.0 & 94 & 35 & 70 & 11.45 & 0.0 & 89 & 57 & 79 \\
\addlinespace[2pt]
Ministral (en) & L0 & 6.22 & 2.6 & 61 & -- & -- & 6.22 & 2.6 & 61 & -- & -- \\
 & random & 6.00 & 3.3 & 50 & 10 & 29 & 5.86 & 3.7 & 42 & 18 & 44 \\
 & familiar & 6.34 & 2.4 & 51 & 5 & 17 & 6.31 & 2.1 & 43 & 10 & 29 \\
 & rare & 5.50 & 7.6 & 48 & 13 & 31 & 5.10 & 8.4 & 40 & 24 & 48 \\
\addlinespace[2pt]
Ministral (bn) & L0 & 8.02 & 0.0 & 96 & -- & -- & 8.02 & 0.0 & 96 & -- & -- \\
 & random & 8.15 & 0.0 & 85 & 21 & 50 & 8.26 & 0.0 & 77 & 36 & 64 \\
 & familiar & 8.24 & 0.0 & 85 & 21 & 51 & 8.42 & 0.0 & 76 & 32 & 63 \\
 & rare & 7.88 & 0.0 & 83 & 24 & 44 & 7.89 & 0.0 & 76 & 41 & 58 \\
\bottomrule
\end{tabular}
\caption{Exp.~1b split measures on all 1,000 items per language (CPU check; L0 repeated under both ratios for reference). Fam.: mean familiarity $f(t)$ of content tokens. Unseen: share of content tokens that never occur in the reference text. Pairs: share of adjacent token pairs that occur in the reference text. Words: share of passage words split. Ans.: share of answerable items whose gold answer span is split. GPU runs: all English rows and Ministral (bn).}
\label{tab:famcheck}
\end{table*}

\begin{table*}[!t]
\centering\scriptsize
\setlength{\tabcolsep}{3pt}
\begin{tabular}{lllllllr}
\toprule
 & & Random$-$L0 & Familiar$-$random & Rare$-$random & Rare$-$familiar & Rare$-$familiar, answer & $n$ \\
 & & & & & & split in neither arm & \\
\midrule
Qwen (en) & $\times$1.10 & $-$2.9$^{*}$ [$-$4.6, $-$1.2] & 2.2 [0.4, 4.0] & 1.5 [$-$0.3, 3.3] & $-$0.7 [$-$2.4, 1.0] & $-$1.9 [$-$3.7, $-$0.3] & 732 \\
 & $\times$1.20 & $-$4.7$^{*}$ [$-$6.6, $-$2.8] & 0.4 [$-$1.6, 2.4] & 0.2 [$-$1.8, 2.2] & $-$0.2 [$-$2.4, 1.9] & $-$1.7 [$-$4.1, 0.5] & 583 \\
Llama (en) & $\times$1.10 & $-$1.3 [$-$3.0, 0.3] & $-$0.4 [$-$2.5, 1.6] & $-$0.1 [$-$2.0, 1.7] & 0.3 [$-$1.7, 2.3] & $-$0.1 [$-$1.9, 1.6] & 692 \\
 & $\times$1.20 & $-$3.9$^{*}$ [$-$5.9, $-$2.0] & 0.8 [$-$1.6, 3.2] & $-$1.0 [$-$3.4, 1.4] & $-$1.8 [$-$4.2, 0.6] & $-$0.6 [$-$2.8, 1.7] & 542 \\
Ministral (en) & $\times$1.10 & $-$3.3$^{*}$ [$-$5.0, $-$1.7] & 0.9 [$-$0.9, 2.7] & 1.0 [$-$0.9, 2.9] & 0.1 [$-$1.7, 1.9] & $-$0.4 [$-$2.2, 1.4] & 732 \\
 & $\times$1.20 & $-$4.6$^{*}$ [$-$6.5, $-$2.7] & 0.6 [$-$1.5, 2.7] & 0.9 [$-$1.3, 3.1] & 0.3 [$-$1.8, 2.4] & $-$0.7 [$-$2.9, 1.5] & 591 \\
Ministral (bn) & $\times$1.10 & $-$3.1$^{*}$ [$-$5.0, $-$1.2] & $-$1.1 [$-$3.2, 1.0] & 2.3 [0.0, 4.5] & 3.4$^{*}$ [1.1, 5.7] & 1.9 [$-$0.9, 4.6] & 581 \\
 & $\times$1.20 & $-$4.7$^{*}$ [$-$7.1, $-$2.3] & $-$3.6$^{*}$ [$-$5.9, $-$1.2] & 0.5 [$-$2.0, 3.0] & 4.1$^{*}$ [1.6, 6.7] & 3.2 [$-$0.2, 6.6] & 501 \\
\bottomrule
\end{tabular}
\caption{Exp.~1b paired contrasts: EM difference in points [95\% paired bootstrap CI], 1,000 items ($n$: items in the answer-unsplit subset). $^{*}$Exact McNemar $p<0.05$ after Holm correction within model $\times$ language.}
\label{tab:paired1b}
\end{table*}

\begin{table*}[!t]
\centering\scriptsize
\setlength{\tabcolsep}{3pt}
\begin{tabular}{lllll}
\toprule
Fit (term: rare vs familiar) & $\times$1.10 & $\times$1.10 + covariates & $\times$1.20 & $\times$1.20 + covariates \\
\midrule
Joint, English (3 models) & $-$0.01 (0.08), $p=0.90$ & 0.04 (0.19), $p=0.82$ & $-$0.05 (0.08), $p=0.49$ & 0.10 (0.23), $p=0.65$ \\
Qwen (en) & $-$0.24 (0.26), $p=0.36$ & 0.73 (0.81), $p=0.37$ & $-$0.05 (0.22), $p=0.83$ & $-$0.62 (0.82), $p=0.45$ \\
Llama (en) & 0.07 (0.22), $p=0.74$ & $-$0.06 (0.67), $p=0.93$ & $-$0.21 (0.15), $p=0.17$ & $-$0.20 (0.62), $p=0.75$ \\
Ministral (en) & 0.03 (0.23), $p=0.91$ & 0.29 (0.40), $p=0.46$ & 0.04 (0.16), $p=0.81$ & 0.32 (0.37), $p=0.39$ \\
Ministral, Bangla interaction & 0.69 (0.31), $p=0.03$ & 0.36 (0.37), $p=0.33$ & 0.46 (0.22), $p=0.04$ & 0.18 (0.25), $p=0.47$ \\
Ministral (bn only) & 0.45 (0.16), $p=0.006$ & 0.38 (0.20), $p=0.06$ & 0.47 (0.15), $p=0.002$ & 0.43 (0.30), $p=0.16$ \\
\addlinespace
Answer span split (joint, + cov.) &  & $-$1.43 (0.10), $p<0.0001$ &  & $-$1.41 (0.09), $p<0.0001$ \\
Share of words split (joint, + cov.) &  & 0.35 (2.29), $p=0.88$ &  & $-$0.25 (1.52), $p=0.87$ \\
\bottomrule
\end{tabular}
\caption{Exp.~1b: all mixed models (log-odds; estimate (SE), $p$; reference arm: familiar). Joint: random intercepts for item and model; per-model and Bangla-only fits: item only. The Ministral per-model fit includes both languages, so its Bangla row is the extra rare$-$familiar effect in Bangla. Covariates: share of passage words split; gold answer span split. All fits converged; none singular.}
\label{tab:glmer1bfull}
\end{table*}

\section{Exp.~2: additional results}\label{app:exp2}
\begin{figure*}[!t]
\centering
\includegraphics[width=0.78\textwidth]{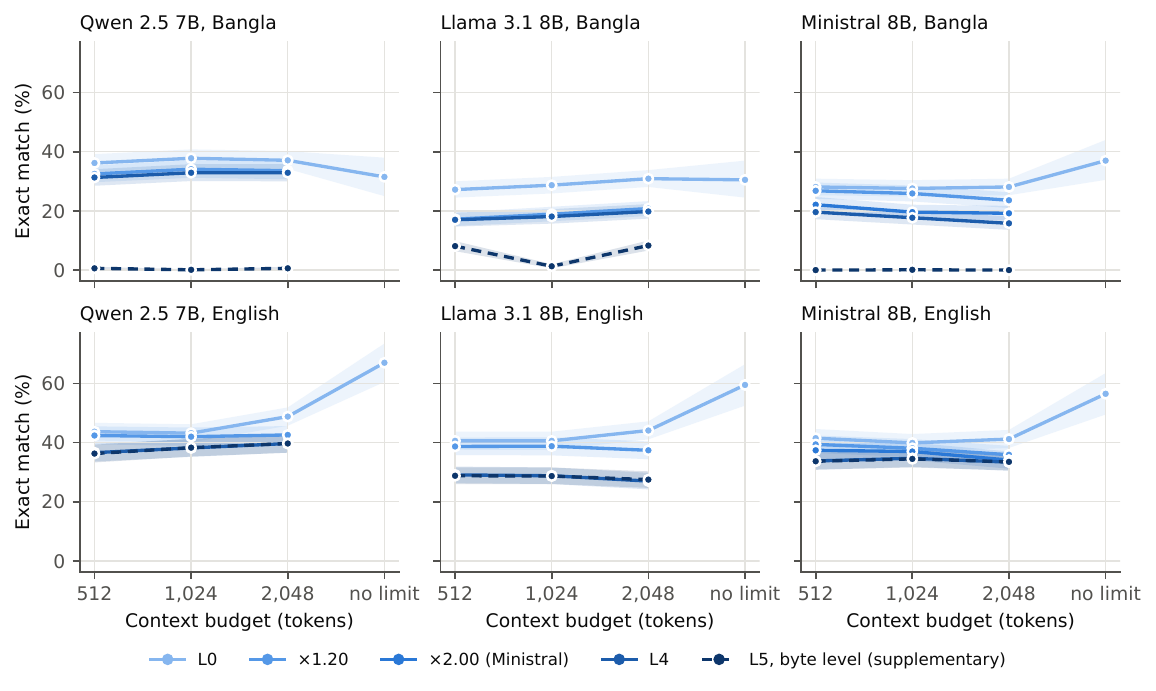}
\caption{Exp.~2: exact match against context budget for Bangla (top) and English (bottom), one line per fragmentation level, with 95\% item-bootstrap CIs.}
\label{fig:exp2}
\end{figure*}

Table~\ref{tab:exp2} and Figure~\ref{fig:exp2} give EM by budget, and Table~\ref{tab:glmer2} the mixed models. Items keep their gold label when the budget cut removes the answer, so EM at a tight budget is bounded by the share of answers still in view plus the unanswerable items. Because the gold passage is at the start for only a third of the items, that share stays below one half at every budget.

\begin{table*}[!t]
\centering\footnotesize
\setlength{\tabcolsep}{4pt}
\begin{tabular}{llrrrrrrr}
\toprule
 & & & \multicolumn{4}{c}{EM at budget} & \multicolumn{2}{c}{Answer retained} \\
\cmidrule(lr){4-7}\cmidrule(lr){8-9}
Model & Level & Tok/word & 512 & 1,024 & 2,048 & No limit & 512 & 2,048 \\
\midrule
\multicolumn{9}{l}{\emph{Bangla}} \\
Qwen 2.5 7B & L0 & 7.39 & 0.362 & 0.378 & 0.371 & 0.315 & 0.21 & 0.32 \\
 & $\times$1.20 & 8.86 & 0.325 & 0.341 & 0.336 & -- & 0.18 & 0.32 \\
 & L4 & 9.46 & 0.313 & 0.329 & 0.329 & -- & 0.17 & 0.32 \\
 & L5$^\dagger$ & 18.49 & 0.006 & 0.001 & 0.006 & -- & 0.12 & 0.26 \\
\addlinespace
Llama 3.1 8B & L0 & 8.39 & 0.272 & 0.287 & 0.309 & 0.305 & 0.19 & 0.32 \\
 & $\times$1.20 & 10.07 & 0.172 & 0.189 & 0.208 & -- & 0.17 & 0.31 \\
 & L4 & 10.48 & 0.170 & 0.181 & 0.198 & -- & 0.16 & 0.31 \\
 & L5$^\dagger$ & 18.49 & 0.081 & 0.013 & 0.083 & -- & 0.12 & 0.26 \\
\addlinespace
Ministral 8B & L0 & 2.88 & 0.281 & 0.276 & 0.281 & 0.370 & 0.31 & 0.45 \\
 & $\times$1.20 & 3.46 & 0.268 & 0.259 & 0.236 & -- & 0.29 & 0.37 \\
 & $\times$2.00 & 5.77 & 0.221 & 0.196 & 0.192 & -- & 0.24 & 0.33 \\
 & L4 & 6.92 & 0.196 & 0.177 & 0.158 & -- & 0.21 & 0.32 \\
 & L5$^\dagger$ & 18.49 & 0.000 & 0.001 & 0.000 & -- & 0.12 & 0.26 \\
\midrule
\multicolumn{9}{l}{\emph{English}} \\
Qwen 2.5 7B & L0 & 1.34 & 0.437 & 0.432 & 0.488 & 0.670 & 0.33 & 0.46 \\
 & $\times$1.20 & 1.61 & 0.424 & 0.420 & 0.426 & -- & 0.32 & 0.33 \\
 & L4 & 6.35 & 0.366 & 0.382 & 0.397 & -- & 0.19 & 0.32 \\
 & L5$^\dagger$ & 6.36 & 0.363 & 0.383 & 0.397 & -- & 0.19 & 0.32 \\
\addlinespace
Llama 3.1 8B & L0 & 1.31 & 0.406 & 0.406 & 0.441 & 0.595 & 0.33 & 0.49 \\
 & $\times$1.20 & 1.57 & 0.387 & 0.388 & 0.374 & -- & 0.32 & 0.34 \\
 & L4 & 6.35 & 0.291 & 0.288 & 0.270 & -- & 0.19 & 0.32 \\
 & L5$^\dagger$ & 6.36 & 0.288 & 0.287 & 0.275 & -- & 0.19 & 0.32 \\
\addlinespace
Ministral 8B & L0 & 1.34 & 0.415 & 0.399 & 0.412 & 0.565 & 0.33 & 0.47 \\
 & $\times$1.20 & 1.61 & 0.394 & 0.381 & 0.359 & -- & 0.32 & 0.34 \\
 & $\times$2.00 & 2.68 & 0.374 & 0.370 & 0.341 & -- & 0.29 & 0.33 \\
 & L4 & 6.35 & 0.338 & 0.347 & 0.334 & -- & 0.19 & 0.32 \\
 & L5$^\dagger$ & 6.36 & 0.337 & 0.345 & 0.335 & -- & 0.19 & 0.32 \\
\bottomrule
\end{tabular}
\caption{Exp.~2: EM by context budget (tokens after fragmentation), and the share of answerable items whose gold answer is still visible at 512 and 2,048 tokens. ``No limit'' was run only at L0 on the first 200 items. $^\dagger$L5 is supplementary.}
\label{tab:exp2}
\end{table*}

\begin{table*}[!t]
\centering\footnotesize
\setlength{\tabcolsep}{4pt}
\begin{tabular}{lllll}
\toprule
 & Frag $\times$ 512 & Frag $\times$ 1,024 & Frag $\times$ Bangla $\times$ 512 & Frag $\times$ Bangla $\times$ 1,024 \\
\midrule
Joint (3 models) & 0.09 (0.08), $p=0.25$ & 0.22 (0.08), $p=0.006$ & 0.76 (0.20), $p<0.001$ & 0.10 (0.20), $p=0.62$ \\
\addlinespace
Qwen 2.5 7B & $-$0.01 (0.20), $p=0.95$ & 0.37 (0.20), $p=0.06$ & $-$0.64 (1.28), $p=0.62$ & $-$1.00 (1.28), $p=0.44$ \\
Llama 3.1 8B & 0.40 (0.15), $p=0.006$ & 0.36 (0.15), $p=0.01$ & $-$0.57 (1.25), $p=0.65$ & $-$0.38 (1.25), $p=0.76$ \\
Ministral 8B & $-$0.11 (0.15), $p=0.45$ & 0.14 (0.15), $p=0.33$ & 0.62 (0.28), $p=0.03$ & 0.05 (0.28), $p=0.85$ \\
\bottomrule
\end{tabular}
\caption{Exp.~2 mixed models (L0--L4; reference English, budget 2,048). Each cell: estimate (SE), $p$. Negative values would mean a steeper fragmentation loss at the tighter budget (H3). All fits converged; none singular.}
\label{tab:glmer2}
\end{table*}

\textbf{Byte level (L5).} On Bangla L5 almost every correct answer is the fixed ``no answer'' reply on the \abGold{} truly unanswerable items; Llama answers no answerable item correctly. Its use of that reply varies with the budget (Table~\ref{tab:l5}), which explains the non-monotone L5 line in Figure~\ref{fig:exp2}: it is model behaviour, not a pipeline error.

\begin{table*}[!t]
\centering\footnotesize
\setlength{\tabcolsep}{3pt}
\begin{tabular}{lrrrr}
\toprule
Model & Budget & Correct & ``No answer'' & Unans. \\
\midrule
Llama 3.1 8B & 512 & 81 & 255 & 311 \\
Llama 3.1 8B & 1,024 & 13 & 45 & 311 \\
Llama 3.1 8B & 2,048 & 83 & 263 & 311 \\
Ministral 8B & 512 & 0 & 0 & 311 \\
Ministral 8B & 1,024 & 1 & 0 & 311 \\
Ministral 8B & 2,048 & 0 & 0 & 311 \\
Qwen 2.5 7B & 512 & 6 & 6 & 311 \\
Qwen 2.5 7B & 1,024 & 1 & 0 & 311 \\
Qwen 2.5 7B & 2,048 & 6 & 0 & 311 \\
\bottomrule
\end{tabular}
\caption{Exp.~2, Bangla L5 (bytes), counts out of 1,000 items: correct answers, answers that are the fixed ``no answer'' reply, and truly unanswerable items.}
\label{tab:l5}
\end{table*}

\section{Deviations from the original plan}\label{app:deviations}
All changes are logged with dates and reasons in the decision log released with the code.
\begin{itemize}\setlength\itemsep{1pt}
\item \textbf{Levels.} The plan's $\times$1.5 and $\times$2.0 levels are not reachable for Bangla on Qwen and Llama (Table~\ref{tab:ceilings}). We used $\times$1.10/1.20/1.25 for both languages, $\times$1.50/2.00 where reachable, L4 and L5, and analyse the measured ratio.
\item \textbf{Third model.} Ministral 8B (Tekken tokenizer) was added to Exp.~1 and~2 because it allows a wider Bangla range.
\item \textbf{Prompt and decoding}, chosen in the pilots: prompt v2 and 128 new tokens.
\item \textbf{Exp.~2.} ``No limit'' was reduced to L0 on 200 items for cost, so H3 compares tighter budgets with 2,048 tokens instead of with no limit.
\item \textbf{Exp.~0 models.} Gemma~2 9B was replaced by Gemma~2 2B (same tokenizer); the optional 14B/32B scale check was dropped because it does not fit free GPUs.
\item \textbf{Exp.~1b and H5} were added after Exp.~1--2. The design, hypothesis and analysis, including the two covariates and running Bangla arms on Ministral only, were fixed before the run.
\item \textbf{Analyses not pre-specified}, reported as descriptive or sensitivity checks only: the matched-range Exp.~1 model; Exp.~0 without TituLLM; the answer-unsplit subset in Exp.~1b; the token anatomy (Table~\ref{tab:anatomy}); Exp.~1 by item type (Table~\ref{tab:answerability}); and the adjacent-pair measure in Table~\ref{tab:famcheck}.
\item \textbf{Not run:} the optional romanized-Bangla experiment (GPU budget).
\end{itemize}

\section{Reproducibility}\label{app:repro}
Each step runs from a script with a fixed configuration in pinned Docker images (CPU: tokenization, fragmentation, scoring, Python statistics; R: mixed models; LaTeX: paper and figures). GPU runs used a pinned image; the package list of every session is saved. Every table, data figure and in-text number in this paper is generated from the result files by script, and the examples in Figure~\ref{fig:operator} are real tokenizer output. Code, configurations, per-item outputs and the decision log will be released.

\end{document}